%% file: main.tex
\pdfoutput=1
\documentclass{article}

\usepackage[utf8]{inputenc}
\usepackage[T1]{fontenc}
\usepackage{microtype}
\usepackage{graphicx}
\usepackage{booktabs}
\usepackage{multirow}
\usepackage{array}
\usepackage[hyperfootnotes=false,bookmarksnumbered=true,bookmarksdepth=2]{hyperref}
\let\papercontentsline\addcontentsline

\usepackage[preprint]{icml2027}
\usepackage{tgtermes}
\let\addcontentsline\papercontentsline
\hypersetup{
  pdftitle={What Must an Agent Remember to Revise Unfinished Work? Separating Information Access from Execution Defaults},
  pdfauthor={Zixing Wang, Xiang Gao, Bingxin Cai, Yibo Zhang, Rui Shu, Tiancheng Xu, Haodong Wang, Haoyu Wang, Chunye Gong},
  pdfsubject={Preprint}
}
\usepackage{amsmath}
\usepackage{amssymb}
\usepackage{mathtools}
\usepackage{amsthm}

\newcommand{\ioBench}{\texorpdfstring{\mbox{\textsc{InterruptOffice}}}{InterruptOffice}}
\newcommand{\ioCore}{\texorpdfstring{\mbox{\textsc{Core}}}{Core}}
\newcommand{\ioSample}{\texorpdfstring{\mbox{\textsc{Core-48}}}{Core-48}}
\newcommand{\ioFreeform}{\texorpdfstring{\mbox{\textsc{Freeform}}}{Freeform}}
\newcommand{\ioPrefix}{\texorpdfstring{\mbox{\textsc{Prefix}}}{Prefix}}
\newcommand{\ioLater}{\texorpdfstring{\mbox{\textsc{Nonprefix}}}{Nonprefix}}

\theoremstyle{plain}
\newtheorem{theorem}{Theorem}
\newtheorem{proposition}{Proposition}

\theoremstyle{definition}
\newtheorem{definition}{Definition}
\theoremstyle{remark}
\newtheorem{remark}{Remark}

\icmltitlerunning{What Must an Agent Remember to Revise Unfinished Work?}
\begin{document}

\twocolumn[
\icmltitle{What Must an Agent Remember to Revise Unfinished Work?\texorpdfstring{\\}{ }%
Separating Information Access from Execution Defaults}

\begin{icmlauthorlist}
\icmlauthor{Zixing Wang}{nudt}
\icmlauthor{Xiang Gao}{nudt}
\icmlauthor{Bingxin Cai}{nudt}
\icmlauthor{Yibo Zhang}{nudt}
\icmlauthor{Rui Shu}{nudt}
\icmlauthor{Tiancheng Xu}{nudt}
\icmlauthor{Haodong Wang}{nudt}
\icmlauthor{Haoyu Wang}{nudt}
\icmlauthor{Chunye Gong}{nudt}
\end{icmlauthorlist}
\icmlaffiliation{nudt}{National University of Defense Technology, Changsha, China}
\icmlcorrespondingauthor{Chunye Gong}{gongchunye@nudt.edu.cn}
\icmlkeywords{Datasets and Benchmarks, Interactive Agents, Mid-Execution Revision, Execution Provenance, Selective Prediction}

\vskip 0.18in
]

\printAffiliationsAndNotice{}

\input{sections/00_abstract}
\input{sections/01_intro}
\input{sections/02_formulation}
\input{sections/03_benchmark}
\input{sections/04_experiments_design}
\input{sections/05_results}
\input{sections/06_related}
\input{sections/07_conclusion}

\clearpage
\pdfbookmark[1]{Impact and AI Disclosure}{statements}
\input{sections/impact_and_ai_disclosure}

\pdfbookmark[1]{References}{ref-list}
\bibliography{refs}
\bibliographystyle{icml2027}

\onecolumn
\appendix
\input{sections/appendix_guide}
\twocolumn
\input{sections/appendix_a_theory}
\input{sections/appendix_b_details}
\input{sections/appendix_b_checks}
\input{sections/appendix_c_datasheet}

\end{document}

%% file: sections/00_abstract.tex
\begin{abstract}
When an agent delivers the right file, how much of the work did the model do? A user interrupts a spreadsheet update to change one cell and keep the rest as planned. If the model returns just that cell, the executor decides whether the pending edits survive. We introduce \ioBench{}, a benchmark for revising unfinished edits. Across $192$ revisions to $48$ spreadsheets and slide decks, we apply each saved response twice, changing only the starting file. On the current files, \texttt{Gemma-4-E4B} trails \texttt{E2B} by $4.7$ percentage points in exact delivery. On the planned files, it leads by $18.2$ points. A preview can show a value yet hide the rule or data needed to recompute it. On $72$ such revisions, \texttt{Qwen4} delivers $12$ correct files with a preview and all $72$ when we add the computation graph and instructions in the same layout. Memory evaluations should report what the model sees and which edits the executor supplies.
\end{abstract}

%% file: sections/01_intro.tex
\section{Introduction}
\label{sec:intro}

An agent enters $42$ in cell \texttt{B10} of a spreadsheet. It has started writing a scope label and queued a second label for the performance driver. The user asks the agent to change $42$ to $48$ and keep everything else as planned. Suppose the model replies with just \texttt{B10=48}. Did it forget the labels?

\begin{figure*}[t]
    \centering
    \includegraphics[width=\textwidth]{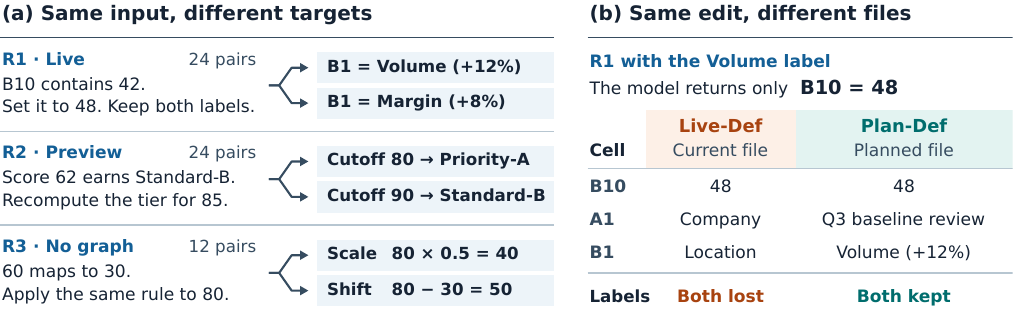}
    \vspace{-5pt}
    \caption{\textbf{(a)} Given only the indicated view, the system can be right at most half the time on equally likely branches (Proposition~\ref{prop:info_loss}). \textbf{(b)} The same edit sets \texttt{B10} to $48$ in both files. Only the plan preserves both pending labels. We shorten cell values for display.}
    \label{fig:overview}
\end{figure*}

The reply alone cannot tell us. The executor determines what the user receives. Applied to the file on disk, the edit leaves both labels missing. Applied to the planned file, the same edit gives the user all three changes (Figure~\ref{fig:overview}b). The system must remember the pending edits. If the executor finishes them, the model can simply say what changed. If the user cancels a label, the same default can restore it by mistake (Appendix~\ref{app:cancel_example}).

This distinction matters when we use the delivered file to judge an agent's memory~\citep{hu2026duplexgui,wu2026officeeditbench,kikuta2026whatelse}. Starting from the current file rewards a model for repeating pending edits. Starting from the plan lets the model leave them out. We can measure how much this choice matters by applying each response twice.

On our $192$ revisions, \texttt{Gemma-4-E2B} delivers nine more correct files than \texttt{E4B} when the executor starts from the current file. With the same responses, \texttt{E4B} delivers $35$ more than \texttt{E2B} when the executor starts from the plan. \textbf{Changing only the executor's default reverses the observed ranking.}

What if the user changes the input to a calculation? In Figure~\ref{fig:overview}a, a score of $62$ earns the standard tier. The user raises the score to $85$. Should the tier change? Cutoffs of $80$ and $90$ both fit the original label. The new score clears $80$ but falls short of $90$. To recompute the tier the agent needs the cutoff, which the planned file omits. Other revisions require the source rows behind an aggregate.

Recent systems track shared state or dependencies~\citep{ning2026controlscope,qi2026revise}, and some benchmarks show agents the planned result~\citep{kikuta2026whatelse}. For the main set of \ioBench{}, we construct $60$ pairs of revisions that look identical under a specified view but require different files. We bound accuracy on these pairs (Section~\ref{sec:formulation}). Appendix~\ref{app:theory} gives conditions under which concurrent writes lead to the same file in any order.

We verify the entire file after each interruption, including spreadsheet formulas and edits made by collaborators. The benchmark covers $48$ spreadsheets and slide decks (Section~\ref{sec:benchmark}). Our $16{,}296$ trials span eight models from five families. We also test new tasks with free-form requests and simulate interruptions on $120$ external JSON tasks. There, the same \texttt{Qwen4} patches yield $24$ more correct objects when applied to the hidden plan (Section~\ref{sec:res_external}).

Even with the rule in hand, a model can miscalculate. We compare asking the model for the final values with letting the executor recompute them. When we hide half the derived nodes across $48$ tasks, symbolic replay makes fewer errors but leaves more requests unanswered (Section~\ref{sec:res_prov}).

%% file: sections/02_formulation.tex
\section{Interrupted Revisions}
\label{sec:formulation}

The spreadsheet in Figure~\ref{fig:overview}b has three relevant versions. The original file tells the agent what to restore if the user asks to undo an edit. The file on disk shows how far the update has progressed. The planned file shows what the user would have received without the interruption.

\subsection{File States and Edits}
\label{sec:setup_formal}

We call each editable field a \emph{slot}. A slot can be an Excel cell or a text or chart run in PowerPoint. Let $\mathcal{K}$ be the finite set of slots and $\mathcal{V}_k$ the countable set of values for slot $k$. A file has state $S \in \mathcal{S} = \prod_{k \in \mathcal{K}} \mathcal{V}_k$. We represent one episode by
\begin{equation}
X = (S_0,\, u_1,\, \Pi_1,\, G_1,\, \rho,\, \omega,\, E_{\mathrm{ext}},\, u_2).
\end{equation}
In Turn~1, the user specifies edits to the original file $S_0$ in request $u_1$. Applying the ordered writes $\Pi_1 = (w_1,\dots,w_L)$ in full would yield the \emph{planned state} $S_1^* := \operatorname{Apply}(S_0, \Pi_1)$. The computation graph $G_1$ records which inputs and rules produced the planned values. For the tier example, the plan records the label and the graph records the cutoff that determined it.

The user interrupts after $\rho \in \{0,\dots,L\}$ writes have committed. The file on disk is now in the \emph{live state} $S_{\mathrm{live}}$. The remaining writes $\Pi_1^{\mathrm{rem}}=(w_{\rho+1},\dots,w_L)$ are either in flight or queued. For the set $P_0$ of in-flight writes, $\omega \in \{\mathrm{commit},\mathrm{abort}\}^{P_0}$ records which commit and which abort. Collaborators may also make edits $E_{\mathrm{ext}}$, at most one per key.

In Turn~2, the user issues revision $u_2$. The intended state $T \in \mathcal{S}$ combines the new edits, preserved planned edits, and any reversions to $S_0$. The reference file $Y^* = \Phi^*(X) \in \mathcal{Y}^* \subseteq \mathcal{S}$ keeps collaborators' edits and takes the rest from $T$. The reconciler flags collaborator edits where $T$ differs from $S_0$, yielding $C^* = \operatorname{keys}(E_{\mathrm{ext}}) \cap \operatorname{supp}(T - S_0)$. Exact delivery matches both $Y^*$ and $C^*$.

\subsection{When Is the Answer Identifiable?}
\label{sec:identifiability}

An interface maps the history to an observation $O = \psi(X)$. If two histories share $o$ but require different files, a policy using $O$ alone cannot guarantee success on both. We call this a \emph{collision}.

\begin{proposition}[Conditional error bound]
\label{prop:info_loss}
Let $O$ be any measurable representation of $X$ and $R^*(O) := \inf_g \mathbb{P}[g(O) \neq Y^*]$ the Bayes-optimal exact-delivery error over deterministic policies $g$. Fix an observation $o$ in the support of $O$ for which two distinct targets $y_A \neq y_B \in \mathcal{Y}^*$ satisfy $p_A(o) := \mathbb{P}(Y^* = y_A \mid O = o) > 0$ and $p_B(o) := \mathbb{P}(Y^* = y_B \mid O = o) > 0$. Then every policy $g$ satisfies
\begin{equation}
\mathbb{P}\!\left(g(O) \neq Y^* \mid O = o\right) \;\ge\; \min\!\big(p_A(o),\, p_B(o)\big) \;>\; 0.
\end{equation}
Suppose $O$ maps paired instances $\{(X_i^{(A)}, X_i^{(B)})\}_{i=1}^M$ to byte-identical observations $O(X_i^{(A)}) = O(X_i^{(B)}) = o_i$. Assume $y_{i,A} \neq y_{i,B}$ and $p_A(o_i) = p_B(o_i) = 1/2$ for every pair. On this slice, any policy using only $O$ achieves at most $50\%$ expected exact-delivery accuracy, so $R^*_{\mathrm{pair}}(O) \ge 1/2$.
\end{proposition}

Proposition~\ref{prop:info_loss} applies to the information available to the whole system. If the executor has a plan hidden from the model, identical prompts alone cannot bound the system's accuracy. Figure~\ref{fig:overview}a illustrates the first three regimes. The fourth tests conflicts and reversions.
\begin{itemize}\setlength{\itemsep}{1pt}\setlength{\topsep}{1pt}\setlength{\parskip}{0pt}
    \item \textbf{\texttt{R1}. Pending writes.} Both histories share $(S_0, S_{\mathrm{live}}, u_1, u_2)$ and identical \texttt{Live} prompts. They differ in a pending write in $\Pi_1^{\mathrm{rem}}$ that $u_2$ asks the agent to keep.
    \item \textbf{\texttt{R2}. Hidden rules or data.} Identical \texttt{Preview} prompts share $(S_0, S_1^*, \Pi_1, u_1, u_2)$. The hidden graphs differ in the tier cutoff, the affine rate, or the source rows for a fixed filter and aggregation rule ($8$ pairs each).
    \item \textbf{\texttt{R3}. Ambiguous rules.} A single point $(x_1,y_1)$ fits both a scaling rule and a shift. In \texttt{R3-Unsafe}, the rules predict different outputs for the same $(x_1,y_1,x_2)$. In \texttt{R3-Safe}, $12$ requests leave $x$ alone and $12$ change $x$ while explicitly holding the dependent slot fixed (\texttt{pin}).
    \item \textbf{\texttt{R4}. Conflicts and reversions.} The agent must detect conflicts with $E_{\mathrm{ext}}$, preserve Excel formulas while reverting other cells, or restore several slots to their values in $S_0$.
\end{itemize}

\subsection{From Prediction to File}
\label{sec:orthogonal_axes}

The model's \emph{view} determines which edits it sees. The executor's \emph{default} determines which edits the user receives when the model leaves a slot out.

\texttt{Rollback} shows the original values of selected slots. \texttt{Live} adds their current values. \texttt{Plan} also lists pending and completed writes in order. A preview shows planned values.

The model can return a patch listing only the slots to update or revert. For each omission, the executor copies the current value (\texttt{Live-Def}) or the planned value (\texttt{Plan-Def}) without another model call. In Figure~\ref{fig:overview}b, the same patch loses both labels under \texttt{Live-Def} and keeps them under \texttt{Plan-Def}.

When the graph $G_1$ is available, the model can write the new values (\texttt{Provenance}) or ask the executor to recompute them (\texttt{SymExec}). In Figure~\ref{fig:overview}a, changing the input to $80$ (\texttt{rebind}) gives $40$ or $50$ depending on the missing rule. The system can ask which value the user intends (Section~\ref{sec:res_ambiguity}).

At write time, a per-key compare-and-swap fence prevents late writes from overwriting a collaborator's edit. For full-slot writes under the assumptions of Theorem~\ref{thm:confluence}, Newman's Lemma~\citep{newman1942equivalence} guarantees the same final state for every order of execution.

%% file: sections/03_benchmark.tex
\section{The \ioBench{} Benchmark}
\label{sec:benchmark}

\subsection{Documents and Requests}
\label{sec:corpus}

We build the main set, \ioCore{}, from $48$ English documents in Office Open XML (OOXML) format. We use $24$ openly licensed PowerPoint decks from \textsc{Zenodo10K}\footnote{\url{https://huggingface.co/datasets/Forceless/Zenodo10K}} and $24$ Excel workbooks from \textsc{SpreadsheetBench}~\citep{ma2024spreadsheetbench} with $3{,}457$ formulas in total. Files contain $34$--$2{,}223$ editable slots, with a median of $134$. No file hash matches a hash from the $93$ development files. Pairwise slide or sheet XML overlap is $0.0\%$.

Each document contributes four episodes to \ioCore{}, for a total of $192$ ($96$ per format, $48$ per regime). We verify $60$ pairs with byte-identical prompts and different targets (Table~\ref{tab:worked_example}). These include $24$ \texttt{R1} pairs under Live, $24$ \texttt{R2} pairs under Preview and $12$ \texttt{R3-Unsafe} pairs without the graph. The $48$ \texttt{R3} episodes split evenly between safe and unsafe requests. Each of the three \texttt{R4} tasks contributes $16$ episodes.

The plan resolves all \texttt{R1} pairs. Even with a preview, only $120$ targets are identifiable (\texttt{R1}, \texttt{R3-Safe}, and \texttt{R4}). The other $72$ episodes form $36$ balanced pairs (\texttt{R2} and \texttt{R3-Unsafe}). Proposition~\ref{prop:info_loss} thus bounds expected accuracy by $(120+72/2)/192=156/192$, about $81.2\%$. The graph reveals the rule or source rows that distinguish each remaining pair, raising the ceiling to $100\%$ (Appendix~\ref{app:both_files}).

To isolate revision from search, we show $8$--$13$ slots in \ioCore{}, including $2$--$4$ targets, $6$--$8$ distractors, and sometimes a separate slot edited by a collaborator. Oracle graphs have $2$--$5$ nodes and draw on four operations. For \ioFreeform{}, we construct new tasks on $40$ of the same documents, with up to $5$ targets and $8$ nodes. Reference generation never calls the hypothesis enumerator or the gate (Appendix~\ref{app:prompts}).

\input{tables/table_worked_example}

\subsection{Checking the Whole File}
\label{sec:verifier}

An \emph{exact delivery} must pass every check on the complete \texttt{.pptx} or \texttt{.xlsx} file. We use one deterministic verifier throughout. All $192$ reference files pass. No original or interrupted file passes.

For slides, the verifier rejects numeric drift, non-finite values, malformed separators, non-ASCII numerals, leading zeros, and scientific notation. For spreadsheets, it checks that formulas retain their \texttt{<f>} tags and absolute references (\texttt{\$}). Plain-text replacements fail in all $16$ formula episodes. All $96$ recalculations in \texttt{LibreOffice 24.2.7.2} Calc agree with the verifier across $16$ reference files, $16$ incorrect planned files, and $64$ model outputs (Appendix~\ref{app:verifier_suite}).

We distinguish six other outcomes. A \emph{conflict alert only} means the system flags a conflict and leaves distractors intact but misses a target outside the conflict. The remaining outcomes are wrong delivery, safe abstention, a parse or schema block, a transport error, and a verifier exception.

\subsection{Evaluation Scope}
\label{sec:scope_external}

\paragraph{Confirmatory and exploratory tests.}
Before inference, we fixed the $48$ documents, $192$ episodes, and seven primary conditions. Symmetric and per-slot previews, alternative gates, reworded \texttt{R3-Safe} requests, partial graphs, \ioFreeform{}, extra models, and thinking runs are exploratory (Appendix~\ref{app:details}). Dropping two decks with split XML text runs preserves the main gains, but four Holm-adjusted $p$-values cross above $0.05$ (Appendix~\ref{app:pos_kikuta}).

\paragraph{Free-form requests.}
In \ioFreeform{}, $40$ distinct revisions cover $60$ episodes ($20$ each in \texttt{R1}, \texttt{R2} and \texttt{R4}). Each of $20$ pairs shares a request.

In \ioPrefix{} ($24$ episodes), the user revises a prefix of the plan. In \ioLater{} ($36$), the first write stays unchanged. Only the file state lists slot IDs. Neither request mentions IDs or synthetic labels. A language model helped draft requests from summaries without hidden targets. We edited and approved the requests. All nine checks passed (Appendix~\ref{app:pos_kikuta}).

\paragraph{External tasks.}
We simulate interruptions on all $120$ \textsc{RevPropBench}~\citep{kikuta2026whatelse} JSON tasks ($40$ scenarios, $9$ domains), comparing official scoring with strict patch validation on $S_{\mathrm{live}}$ (Appendix~\ref{app:prompt_examples}). Our planned public release will include MIT-licensed code, the corpus, evaluation records, and a datasheet, excluding NTT files (Appendix~\ref{app:datasheet}).

%% file: tables/table_worked_example.tex
\begin{table*}[t]
\centering
\caption{\textbf{The same request can require different edits.} Each row pairs two histories with identical prompts in the stated view. Rows 1--3 use \ioCore{}. Row 4 uses \ioPrefix{}, the $24$ \ioFreeform{} episodes that revise a prefix of the plan. We shorten file IDs and requests (Appendix~\ref{app:provenance}).}
\label{tab:worked_example}
\fontsize{8}{9.2}\selectfont
\setlength{\tabcolsep}{3pt}
\begin{tabular}{@{}>{\raggedright\arraybackslash}p{0.108\textwidth}>{\raggedright\arraybackslash}p{0.331\textwidth}>{\raggedright\arraybackslash}p{0.235\textwidth}>{\raggedright\arraybackslash}p{\dimexpr0.326\textwidth-18pt\relax}@{}}
\toprule
\textbf{View and file} & \textbf{Original request and revision} & \textbf{Shared context} & \textbf{How the correct files differ} \\
\midrule
\textbf{R1} Live \newline\texttt{SSB6-247} &
Set B10 to $42$, label A1 with the Q3 scope and add a driver in B1. Change only B10 to $48$. &
B10 shows $42$. The A1 write is in flight and the B1 write is queued. &
Both set B10 to $48$. B1 must read ``Driver:~Volume~(+12\%)'' or ``Driver:~Margin~(+8\%)''. \\
\addlinespace[3pt]
\textbf{R2} Preview \newline\texttt{SSB6-493} &
Use the three-tier rule for $62$ in A2. Then set A2 to $85$ and recompute the tier in A1. &
Both show ``Tier:~Standard-B''. Only $G_1$ gives the cutoff. &
A cutoff of $80$ gives ``Tier:~Priority-A''. A cutoff of $90$ leaves ``Tier:~Standard-B''. \\
\addlinespace[3pt]
\textbf{R3} No graph \newline\texttt{SSB6-493} &
For $x{=}60$, set A2 to $30$ and mark A1 pending. Reapply the same rule to $x{=}80$ in A2. &
Both $0.5x$ and $x{-}30$ fit the observed pair $(60,30)$. &
Halving gives $40$. Subtracting $30$ gives $50$. One clarification resolves the choice. \\
\addlinespace[3pt]
\textbf{\ioPrefix{}} Live \newline\texttt{ZEN6-02} &
Set the mean stay after hip replacement to $4.1$ days. Schedule surgery $6$ days a week including Saturday morning and add an evening rule. Then cut the stay to $3.8$ days. &
The evening rule is queued. The state lists slot IDs. Neither request includes IDs or synthetic labels. &
Both need $3.8$ days and the new schedule. The evening rule calls for two primary procedures or one revision. \\
\bottomrule
\end{tabular}
\end{table*}

%% file: sections/04_experiments_design.tex
\section{Experimental Design}
\label{sec:exp_design}

\begin{figure*}[t]
    \centering
    \includegraphics[width=\textwidth]{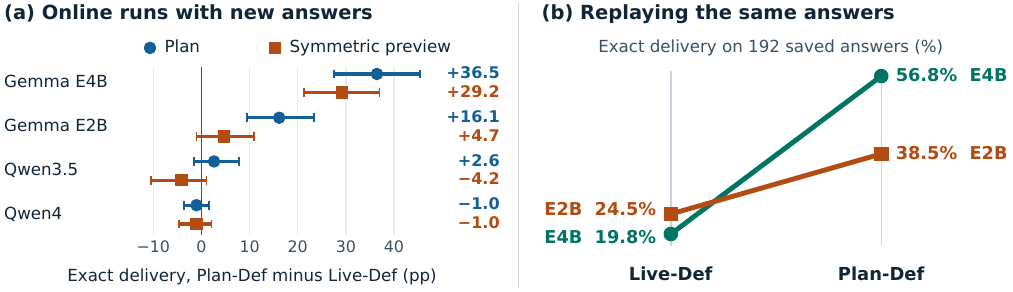}
    \vspace{-5pt}
    \caption{\textbf{The Gemma ranking reverses even when the answers stay fixed.} \textbf{(a)} Online, the model knows the default. Points show the change from \texttt{Live-Def} to \texttt{Plan-Def} in each view, with $95\%$ bootstrap intervals clustered by document ($192$ episodes, $48$ documents). \textbf{(b)} We apply the same $192$ saved \texttt{Plan (Live-Def)} answers per Gemma model to each starting file. Only the starting file changes.}
    \label{fig:factorial_2x2}
\end{figure*}

\paragraph{Views and defaults.}
Our $2\times2$ design crosses two views with two defaults. We name the view first. In \texttt{Plan (Live-Def)}, the model sees the plan but omitted values come from the current file. The symmetric preview (\texttt{Prev}$_{\mathrm{sym}}$) adds planned values to \texttt{Plan}. Neither view lists the differences between files.

In \emph{online runs}, we tell the model the default. Within each view, the $192$ user messages stay fixed but the answers can change. To isolate the executor's contribution, we apply \texttt{Plan-Def} to saved \texttt{Plan (Live-Def)} responses. Across eight configurations, this \emph{fixed-output replay} preserves all edits in $1{,}337$ executable responses and leaves $55$ blocked.

\paragraph{Graph access.}
To control for layout, we group original and planned values by slot in both conditions. This \emph{per-slot preview} (\texttt{Prev}$_{\mathrm{perslot}}$) becomes \texttt{Provenance} when we add $G_1$ and its instructions. The plan marks completed writes, so neither view lists live values separately. Both use JSON \texttt{updates} and \texttt{revert} fields. For symbolic replay (\texttt{SymExec}), the model writes a program in an intermediate representation (IR). The executor runs it on $G_1$ to change parameters, pin or revert nodes, or patch slots.

\paragraph{When rules disagree.}
In \texttt{No-Prov Gate}, the model sees inferred variables and constraints in place of $G_1$. On \texttt{R3}, we replay each parsed edit under \hyperref[app:policyguide]{seven policies} (p.~\pageref{app:policyguide}). \texttt{Gate-Off} picks shift or scale. \texttt{Gate-On} commits if every compatible rule yields the same defined file. In Figure~\ref{fig:overview}a, writing $40$ directly makes both files identical. \texttt{No-Override} checks whether the rules disagree on the new input before accepting that write.

Either gate can ask an oracle to choose among the proposed values. The oracle cannot add an option or fix the parse. We measure risk as the fraction of delivered files that are wrong. Risk is undefined if the system delivers none.

\input{tables/table1_main_v6}

\paragraph{Models and tasks.}
Each open model uses one RTX~4090, greedy decoding and an $8{,}192$-token context (Appendix Table~\ref{tab:app_provenance}). We compare \texttt{Gemma-4-E2B} and \texttt{E4B} in BF16 on \texttt{vLLM 0.34.0}~\citep{gemma2026gemma4}. The other primary models are \texttt{Qwen3.5-4B} with thinking off~\citep{qwen2025qwen3,qwen2026qwen35} and \texttt{Qwen4-35B-A3B}~\citep{qwen2026qwen4}, a mixture-of-experts model quantized to \texttt{UD-IQ4\_XS} GGUF.

We also test \texttt{GLM-4-9B-Chat}~\citep{glm2024chatglm}, \texttt{Qwen3-4B}~\citep{qwen2025qwen3}, and \texttt{Llama-3.2-3B-Instruct}~\citep{grattafiori2024llama3} on \texttt{Plan} with both defaults, \texttt{Prev}$_{\mathrm{perslot}}$, and \texttt{Provenance}.

For \texttt{Gemini-4-Hydrogen (Low)}, we make $600$ cloud API calls with stochastic decoding on \ioSample{}, \ioPrefix{} and all $48$ \texttt{R3} episodes. \ioSample{} draws $12$ episodes per regime from \ioCore{}, covering $33$ documents. \texttt{Pass@2s} is the fraction of trials with exact delivery within $2.0$ seconds.

\paragraph{Statistical tests.}
All $16{,}296$ trials ($1{,}920$ JSON) passed prompt-hash checks without transport or verifier errors. We cluster sign-flip tests and $95\%$ bootstrap intervals by document or JSON scenario; primary comparisons use exact tests with Holm corrections ($H_7$ within model, $H_{28}$ across four; Tables~\ref{tab:factorial_stats} and~\ref{tab:app_full_dp}--\ref{tab:app_crossfamily_opaque}).

%% file: tables/table1_main_v6.tex
\begin{table*}[t]
\centering
\caption{\textbf{Online exact delivery on \ioCore{} (\%).} We tell each model the default before it answers ($192$ episodes on $48$ documents). Figure~\ref{fig:factorial_2x2}b reuses saved answers. Bold marks the higher Gemma score in each Plan and Preview row. Italics mark column maxima. See Appendix~\ref{app:prompts} for settings and Tables~\ref{tab:app_legacy_preview} and~\ref{tab:app_stratified_full} for earlier previews, blocks and subsets.}
\label{tab:main_v6}
\setlength{\tabcolsep}{2pt}
\fontsize{9}{9.5}\selectfont
\setlength{\aboverulesep}{1.5pt}
\setlength{\belowrulesep}{1.5pt}
\begin{tabular*}{\textwidth}{@{\extracolsep{\fill}}llccccc@{}}
\toprule
\textbf{Condition} & \textbf{How the file is completed} & \textbf{Qwen4-35B} & \textbf{Qwen3.5-4B} & \textbf{Gemma-4-E4B} & \textbf{Gemma-4-E2B} & \textbf{Mean} \\
\midrule
Live       & Current file ($S_{\mathrm{live}}$) & 31.8 & 8.9 & 19.8 & 12.5 & 18.2 \\
Rollback   & Initial file ($S_0$) & 26.0 & 14.1 & 12.0 & 17.2 & 17.3 \\
\midrule
\multirow{2}{*}{Plan} & Current file (Live-Def) & 62.0 & 18.8 & 19.8 & \textbf{24.5} & 31.2 \\
 & Planned file (Plan-Def) & 60.9 & 21.4 & \textbf{56.2} & 40.6 & 44.8 \\
\addlinespace[1.5pt]
\multirow{2}{*}{Preview (Prev$_{\mathrm{sym}}$)} & Current file (Live-Def) & 64.6 & 35.9 & 27.1 & \textbf{33.3} & 40.2 \\
 & Planned file (Plan-Def) & 63.5 & 31.8 & \textbf{56.2} & 38.0 & 47.4 \\
\midrule
Provenance & Direct edits on $S_1^*$ & 97.4 & 46.9 & 77.6 & 43.2 & 66.3 \\
SymExec & Replay on $G_1$ & \emph{99.5} & \emph{77.6} & \emph{92.7} & \emph{49.0} & \emph{79.7} \\
No-Prov Gate & Inferred rules and gate & 65.6 & 40.1 & 58.3 & 32.8 & 49.2 \\
\bottomrule
\end{tabular*}
\parbox{\textwidth}{\footnotesize Ceilings (Prop.~\ref{prop:info_loss}) are $81.2\%$ ($156/192$) for Preview and $100\%$ ($192/192$) for Provenance. Six $u_2$ patterns match $126/192$ requests.}
\end{table*}

%% file: sections/05_results.tex
\section{Results}
\label{sec:results}

\subsection{Who Completes the Pending Edits?}
\label{sec:res_main}

\input{tables/table2_factorial_stats}

\begin{figure*}[t]
    \centering
    \includegraphics[width=\textwidth]{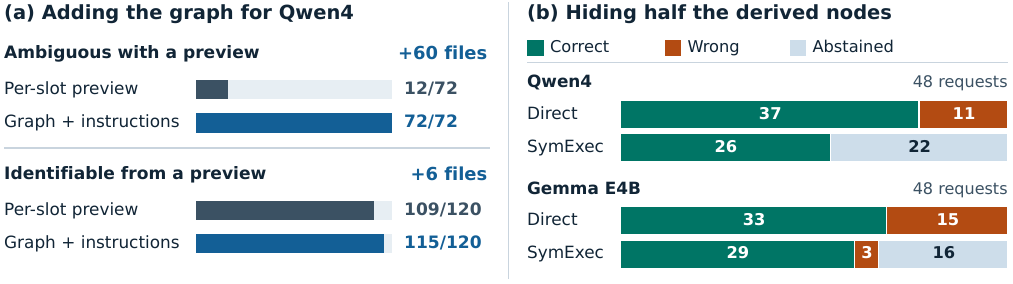}
    \vspace{-5pt}
    \caption{\textbf{(a)} With the layout fixed, adding the graph and instructions yields $66$ more correct files for \texttt{Qwen4}. \textbf{(b)} With $30$ of $60$ derived nodes hidden, direct editing delivers more correct and more incorrect files than \texttt{SymExec} on the same $48$ requests.}
    \label{fig:prov_external}
\end{figure*}

All four primary models score $0/48$ on \texttt{R1} under both \texttt{Live} and \texttt{Rollback}. We next give them the plan and ask them to include pending edits. Starting from the current file, \texttt{E2B} leads \texttt{E4B} on the full $192$ episodes ($24.5\%$ vs.\ $19.8\%$).

We apply the same edits to the planned files (Figure~\ref{fig:factorial_2x2}b). \texttt{E4B} now leads $56.8\%$ to $38.5\%$. It gains $71$ correct files ($p{=}0.0001$), compared with $27$ for \texttt{E2B} ($p{=}0.0004$).

\paragraph{Omissions and reversions.}
In $136$ episodes the user wants to keep pending writes. We checked the responses post hoc, counting a write as omitted only if the patch is executable and neither updates nor reverts that slot. Starting from the plan fixes $71$ of $93$ files with omissions for \texttt{E4B} and $27$ of $42$ for \texttt{E2B}.

For the request in Figure~\ref{fig:overview}b, \texttt{Qwen3.5} explicitly reverts both labels. Neither default can restore them. In $69$ replies, it names every pending slot the user wants to keep but reverts at least one. In $26$ other replies it leaves a slot out. The executor fixes $10$ of those $26$ files (Appendix~\ref{app:legacy_preview}).

\paragraph{How much does task mix matter?}
The $95\%$ interval for the initial $4.7$-point lead of \texttt{E2B} includes zero ($[-2.6,12.5]$). In a post hoc comparison, \texttt{E4B} gains $22.9$ percentage points more than \texttt{E2B} ($95\%$ interval $[14.6,31.8]$, $p{=}9.3{\times}10^{-6}$). The plan fixes $30$ more files for \texttt{E4B} than for \texttt{E2B} on \texttt{R1} and $14$ more on \texttt{R4}. Without \texttt{R1}, \texttt{E4B} already leads under \texttt{Live-Def} and still gains $9.7$ points more ($p{=}0.0026$, Appendix~\ref{app:legacy_preview}).

\paragraph{Online runs.}
The ranking also reverses when the models know the default before answering (Figure~\ref{fig:factorial_2x2}a, Tables~\ref{tab:main_v6} and~\ref{tab:factorial_stats}). With the plan, \texttt{E4B} gains $36.5$ points online ($p_{\mathrm{adj}}{<}10^{-5}$), close to its $37.0$-point gain in replay. The totals differ by just one file, but seven outcomes change. Fresh answers gain three correct deliveries and lose four (Appendix~\ref{app:matched_outputs}).

\paragraph{Previews.}
Only \texttt{Qwen3.5} gains significantly from the symmetric preview ($17.2$ points under \texttt{Live-Def}, $10.4$ under \texttt{Plan-Def}, both $p_{\mathrm{adj}}{<}0.04$). Under \texttt{Live-Def}, the preview corrects $38$ errors and introduces five. Most of the net gain ($28$ of $33$ files) comes from \texttt{R1}, where the model can copy pending values. Neither gain is significant outside \texttt{R1} or on \ioFreeform{}.

\subsection{When Does Symbolic Replay Help?}
\label{sec:res_prov}

\paragraph{Recovering the rule.}
On the $72$ ambiguous episodes ($48$ \texttt{R2}, $24$ \texttt{R3-Unsafe}), the four primary models score at most $9/72$ with a symmetric preview (Appendix Table~\ref{tab:app_stratified_full}). In the per-slot layout, \texttt{Qwen4} gets $12/72$ right with a preview and $72/72$ with the graph and instructions (Figure~\ref{fig:prov_external}a). These cases account for $60$ of the net gain of $66$ files. On the other $120$ episodes, it gains nine files and loses three.

Across $192$ episodes, adding the graph and instructions improves direct editing by $34.4$ points for \texttt{Qwen4}, $20.8$ for \texttt{E4B} and $8.9$ for \texttt{Qwen3.5} ($H_4{<}0.05$). Neither preview format has a significant advantage in any of the five models (Appendix Table~\ref{tab:app_perslot}).

\input{tables/table3_ambiguity_and_external}

\begin{figure*}[t]
    \centering
    \includegraphics[width=\textwidth]{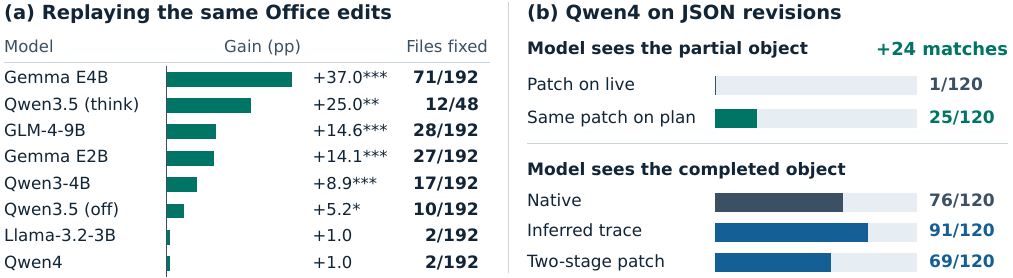}
    \vspace{-5pt}
    \caption{\textbf{(a)} Files fixed by \texttt{Plan-Def} out of all saved responses (unadjusted permutation tests, $^*p{<}0.05$, $^{**}{<}0.01$, $^{***}{<}0.001$). \textbf{(b)} The first two rows reuse the same patches. In the last three, the model sees the completed JSON object.}
    \label{fig:crossfamily_degradation}
\end{figure*}

\paragraph{Applying the rule.}
With only the preview, a deterministic system can solve at most one side of each pair (Proposition~\ref{prop:info_loss}). A post hoc check shows that with the graph, \texttt{Qwen4} gets both files right on all $36$ pairs by direct editing. \texttt{E4B} solves $10$ pairs this way and $32$ with \texttt{SymExec} (Appendix~\ref{app:both_files}).

On affine tasks, \texttt{E4B} improves from $1/16$ to $16/16$. \texttt{SymExec} also changes how the model specifies edits. For \texttt{Qwen3.5}, fewer spurious reversions on conflict tasks account for $14$ of its $59$ net gains (Appendix~\ref{app:regime_breakdown}).

\paragraph{Incomplete records.}
We mask $30$ of $60$ derived nodes in \ioSample{}. This affects $26$ of the $48$ episodes. For \texttt{Qwen4}, direct editing now leads \texttt{SymExec} ($77.1\%$ vs.\ $54.2\%$, $p{=}0.0020$, Figure~\ref{fig:prov_external}b).

We paired the results by episode post hoc. Both methods succeed on all $26$ files that \texttt{SymExec} delivers. On the $22$ requests where it abstains, direct editing gets $11$ right and $11$ wrong.

For \texttt{E4B}, direct editing succeeds on just $2$ of the $16$ abstentions. Its lead is smaller and not significant ($68.8\%$ vs.\ $60.4\%$). Direct editing makes $15$ errors in $48$ deliveries and \texttt{SymExec} makes $3$ in $32$. With no graph at all, both models solve $28/48$ using the per-slot preview (Appendix Table~\ref{tab:app_crossfamily_opaque}).

\paragraph{Extra reasoning time.}
On \ioSample{}, \texttt{Qwen3.5} with the graph and a $512$-token thinking budget scores $68.8\%$ on direct edits (median $7.73$ seconds). Without the graph it solves just $1/12$ \texttt{R2} tasks with the symmetric preview or the plan under \texttt{Plan-Def}. \texttt{SymExec} reaches $77.1\%$ without thinking ($1.62$ seconds) and $87.5\%$ with it (Appendix Table~\ref{tab:app_thinking}).

\subsection{Do the Findings Generalize?}
\label{sec:res_external}

\paragraph{Executor defaults.}
All eight configurations deliver more correct files when we replay their edits on the plan. Of $1{,}392$ saved responses, $324$ succeed on the current file. The plan preserves all $324$ successes and adds $169$. Gains range from $1.0$ to $37.0$ points, with unadjusted $p{<}0.005$ for five configurations across three families (Figure~\ref{fig:crossfamily_degradation}a).

Whether the plan helps depends on what the user still wants. Suppose the user cancels the edit to \texttt{A1} in Figure~\ref{fig:overview}b but keeps the one to \texttt{B1}. A hand-written patch that writes the planned label to \texttt{B1} and omits \texttt{A1} succeeds on the current file. Applying that same patch to the plan restores the canceled label in \texttt{A1} (Table~\ref{tab:cancel_example}).

\paragraph{Model rankings.}
The Gemma ranking depends on the task mix. Excluding \texttt{R1} eliminates the reversal in replay (Section~\ref{sec:res_main}). It recurs in online runs on \ioLater{}, where the first write stays unchanged. With a preview, \texttt{Plan-Def} lifts \texttt{E4B} from $11.1\%$ to $52.8\%$, ahead of \texttt{E2B}. Across \ioFreeform{}, \texttt{E4B} gains $30.0$ points with the plan and $33.3$ with the preview (both $H_7{<}0.05$, Table~\ref{tab:app_nat60}).

\paragraph{Graph access.}
The graph and instructions yield no significant gain over the per-slot preview for \texttt{GLM}, \texttt{Qwen3-4B} or \texttt{Llama} (Table~\ref{tab:app_crossfamily_opaque}A). On \ioSample{}, \texttt{Gemini-4-H} misses the same $16$ files with either preview under \texttt{Plan-Def}. Adding the graph and instructions in the per-slot layout fixes all $16$ ($32/48$ to $48/48$, $p{=}0.0039$).

Under \texttt{Live-Def}, showing Gemini the plan raises accuracy from $37.5\%$ to $64.6\%$ on \ioSample{} ($p{=}0.0156$). On \ioPrefix{}, Gemini scores $18/24$ with the symmetric preview under \texttt{Plan-Def} and $24/24$ with \texttt{Provenance}. The layout also changes here (Table~\ref{tab:app_frontier}B).

\paragraph{JSON revisions.}
On \textsc{RevPropBench-120}, \texttt{Qwen4} leads under both defaults. Its patches match $1/120$ targets on the partial object and $25/120$ on the hidden plan (Figure~\ref{fig:crossfamily_degradation}b).

\texttt{Native} shows the full object~\citep{kikuta2026whatelse}. Adding history and inferred dependencies (\texttt{Inferred Trace}) raises \texttt{Qwen4} to $75.8\%$ and \texttt{Qwen3.5} to $29.2\%$. An $80$-edge cap truncates $27/120$ traces. Splitting direct from dependent edits (\texttt{Two-Stage}) raises \texttt{E2B} to $14.2\%$. Neither improves significantly on \texttt{Native} for \texttt{E4B} (Table~\ref{tab:ambiguity_external}B).

\subsection{When Should the Agent Ask?}
\label{sec:res_ambiguity}

If $60$ maps to $30$, should $80$ map to $40$ or $50$ (Figure~\ref{fig:overview}a)? A model can bypass \texttt{Gate-On} by writing either value directly. On the $24$ \texttt{R3-Unsafe} requests, \texttt{Qwen4} delivers six files and gets three wrong. Every file the 2B--4B models deliver is wrong (Table~\ref{tab:ambiguity_external}A and Appendix Figure~\ref{fig:nat24_amb}b).

Under \texttt{No-Override}, \texttt{Qwen4}, \texttt{Qwen3.5}, \texttt{E4B}, and \texttt{Gemini-4-H} abstain on all $24$ unsafe requests, leaving risk undefined. One oracle clarification yields $20/24$ correct files for \texttt{Qwen3.5} and $24/24$ for the other three, with no wrong commits. On safe requests, \texttt{Gemini-4-H} gets $24/24$ right and \texttt{E4B} makes $7$ errors.

\paragraph{When the gate misses an error.}
\texttt{E2B} abstains on $12$ unsafe requests and the parser blocks two responses. All $10$ other deliveries are wrong. A post hoc check of these five pairs shows that the model always leaves \texttt{rebind} empty and patches in the old number. In one pair, $x$ rises from $100$ to $130$. The rules $1.5x$ and $x+50$ now give $195$ and $180$ minutes. The model writes $150$. Since the parsed edit omits the input change, both rules yield the same file and the gate never asks for clarification. This violates the exact parsing assumption in Appendix~\ref{app:selective_gate}.

\paragraph{Sensitivity to wording.}
All $24$ safe requests share the phrase \texttt{"Status: confirmed for release"}, limiting what they reveal about ambiguity in free text.

Replacing it with $24$ distinct phrases leaves \texttt{Qwen4} with $23$ correct, up from $22$, and one abstention. \texttt{E4B} drops from $15$ to $11$ correct. Of its $11$ errors, $7$ occur on requests that leave $x$ unchanged and $4$ on requests that pin the output (Appendix Table~\ref{tab:app_crossfamily_opaque}).

%% file: tables/table2_factorial_stats.tex
\begin{table*}[t]
\centering
\caption{\textbf{Online exact delivery, change in percentage points [95\% CI].} Preview is the exploratory symmetric view. Exact two-sided sign-flip tests cluster $192$ episodes by $48$ documents. Bold marks $H_7{<}0.05$ after Holm correction within a model. A dagger marks significance only within a model. Stars use all $28$ tests ($^*H_{28}{<}0.05$, $^{**}{<}0.01$, $^{***}{<}10^{-3}$). See Appendix Table~\ref{tab:app_full_dp}.}
\label{tab:factorial_stats}
\setlength{\tabcolsep}{1pt}
\setlength{\aboverulesep}{1.5pt}
\setlength{\belowrulesep}{1.5pt}
\fontsize{8}{9.2}\selectfont
\begin{tabular*}{\textwidth}{@{\extracolsep{\fill}}lcccc@{}}
\toprule
\textbf{Online comparison (first minus second)} & \textbf{Qwen4-35B} & \textbf{Qwen3.5-4B} & \textbf{Gemma-4-E4B} & \textbf{Gemma-4-E2B} \\
\midrule
Plan (Live-Def) vs. Live & \textbf{+30.2 [+22.4,+38.0]$^{***}$} & \textbf{+9.9 [+3.6,+17.2]$^\dagger$} & +0.0 [$-$5.2,+5.2] & \textbf{+12.0 [+6.8,+17.7]$^{**}$} \\
Plan (Plan-Def) vs. Plan (Live-Def) & $-$1.0 [$-$3.6,+1.6] & +2.6 [$-$1.6,+7.8] & \textbf{+36.5 [+27.6,+45.3]$^{***}$} & \textbf{+16.1 [+9.4,+23.4]$^{***}$} \\
Preview (Plan-Def) vs. Preview (Live-Def) & $-$1.0 [$-$4.7,+2.1] & $-$4.2 [$-$10.4,+1.0] & \textbf{+29.2 [+21.4,+37.0]$^{***}$} & +4.7 [$-$1.0,+10.9] \\
Preview (Live-Def) vs. Plan (Live-Def) & +2.6 [$-$1.0,+6.2] & \textbf{+17.2 [+8.9,+26.0]$^{**}$} & +7.3 [+2.1,+13.0] & +8.9 [+1.6,+16.1] \\
Preview (Plan-Def) vs. Plan (Plan-Def) & +2.6 [$-$1.6,+7.3] & \textbf{+10.4 [+4.7,+16.7]$^{*}$} & +0.0 [$-$4.2,+3.6] & $-$2.6 [$-$8.9,+3.6] \\
Provenance vs. Preview (Plan-Def) & \textbf{+33.9 [+22.9,+45.8]$^{***}$} & \textbf{+15.1 [+6.2,+23.4]$^{*}$} & \textbf{+21.4 [+13.5,+29.7]$^{***}$} & +5.2 [$-$1.6,+12.0] \\
SymExec vs. Provenance & +2.1 [+0.5,+4.2] & \textbf{+30.7 [+21.4,+40.1]$^{***}$} & \textbf{+15.1 [+6.8,+24.5]$^{*}$} & +5.7 [$-$2.1,+13.5] \\
\bottomrule
\end{tabular*}
\parbox{\textwidth}{\footnotesize Qwen4 gains one file with SymExec over Provenance in each of four documents and ties elsewhere. The bootstrap CI excludes zero, but the exact test gives $p{=}2/2^4{=}0.1250$. Appendix Table~\ref{tab:app_perslot} separates preview format ($-0.5$ to $+6.2$ points, $H_4{\ge}0.54$) from the graph and instructions ($+34.4$ for Qwen4, $+20.8$ for E4B and $+8.9$ for Qwen3.5, $H_4{<}0.05$).}
\end{table*}

%% file: tables/table3_ambiguity_and_external.tex
\begin{table*}[t]
\centering
\caption{\textbf{Gating, JSON revisions and free-form requests.} A replays saved responses (Appendix Figure~\ref{fig:nat24_amb}b). Risk is the fraction of delivered files that are wrong. B covers $40$ JSON scenarios and $40$ \ioFreeform{} documents (Appendix~\ref{app:pos_kikuta}, Table~\ref{tab:app_nat60}). Stars compare Native with the live patch and each trace method with Native ($^*H_6{<}0.05$, $^{**}{<}0.01$, $^{***}{<}10^{-3}$).}
\label{tab:ambiguity_external}
\fontsize{8}{8.7}\selectfont
\setlength{\tabcolsep}{1.2pt}
\setlength{\aboverulesep}{0.8pt}
\setlength{\belowrulesep}{0.8pt}
\begin{tabular*}{\textwidth}{@{\extracolsep{\fill}}lcccccccccc@{}}
\toprule
\multicolumn{8}{@{}l}{\textbf{A. R3-Unsafe} ($24$ requests)} & \multicolumn{3}{c@{}}{\textbf{R3-Safe} ($24$ requests)} \\
\cmidrule(r){1-8}\cmidrule(l){9-11}
& \textbf{Gate-Off} & \textbf{Gate-On} & \multicolumn{2}{c}{\textbf{No-Override}} & \multicolumn{3}{c}{\textbf{No-Override + oracle}} & \multicolumn{3}{c@{}}{\textbf{No-Override}} \\
\cmidrule(lr){2-2}\cmidrule(lr){3-3}\cmidrule(lr){4-5}\cmidrule(lr){6-8}\cmidrule(l){9-11}
\textbf{Model} & Exact & Risk & Risk & Abstain & Exact & Wrong & Abstain & Exact & Wrong & Abstain \\
\midrule
Qwen4-35B        & 12 & 3/6 (50\%)    & ---                    & 24 & 24 & 0 & 0 & 22 & 0 & 2 \\
Qwen3.5-4B       &  3 & 14/14 (100\%) & ---                    & 24 & 20 & 0 & 4 & 22 & 0 & 2 \\
Gemma-4-E4B      & 10 & 4/4 (100\%)   & ---                    & 24 & 24 & 0 & 0 & 15 & 7 & 2 \\
Gemma-4-E2B      &  0 & 22/22 (100\%) & \textbf{10/10} (100\%) & 12 & 12 & \textbf{10} & 0 & 8 & 3 & 10 \\
Gemini-4-H (Low) & 12 & ---           & ---                    & 24 & 24 & 0 & 0 & 24 & 0 & 0 \\
\midrule
\end{tabular*}
\begin{tabular*}{\textwidth}{@{\extracolsep{\fill}}lccccccccc@{}}
\multicolumn{6}{@{}l}{\textbf{B. \textsc{RevPropBench-120}} (exact match, \%)} & \multicolumn{4}{c@{}}{\textbf{\ioFreeform{}} (exact delivery, \%)} \\
\cmidrule(r){1-6}\cmidrule(l){7-10}
\textbf{Model} & Patch on live & Patch on plan & Native & Inferred Trace & Two-Stage & Live & Plan (Plan-Def) & Provenance & SymExec \\
\midrule
Qwen4-35B   & 0.8 & 20.8 & 63.3$^{***}$ & 75.8$^{**}$  & 57.5 & 26.7 & 70.0 & 98.3 & 98.3 \\
Qwen3.5-4B  & 0.0 & 3.3  & 12.5$^{**}$  & 29.2$^{***}$ & 22.5 & 10.0 & 40.0 & 53.3 & 75.0 \\
Gemma-4-E4B & 0.0 & 2.5  & 11.7$^{*}$   & 14.2 & 24.2 & 16.7 & 53.3 & 73.3 & 86.7 \\
Gemma-4-E2B & 0.0 & 1.7  & 4.2 & 8.3 & 14.2$^{*}$ & 8.3 & 35.0 & 28.3 & 25.0 \\
\bottomrule
\end{tabular*}
\parbox{\textwidth}{\footnotesize A reports counts except for risk (--- if no files were delivered). The parser blocks $2$ unsafe and $3$ safe responses from E2B. Shift and scale tie under Gate-Off. The $|H_D|{>}1$ rule scores $0.0\%$. B reuses the same patches in the first two columns.}
\end{table*}

%% file: sections/06_related.tex
\section{Related Work}
\label{sec:related}

\paragraph{Who fills omitted fields?}
\textsc{LeaveItOutBench}~\citep{suppa2026leaveitout} collects separate responses when a tool preserves or resets omitted fields. Our online runs likewise tell the model what the executor will do. To measure the executor's contribution alone, we keep the response fixed and change which file supplies omitted values. This choice can reorder models, as can changes to step limits, grading, or the time allowed for delayed writes~\citep{masters2026rollout,casheekar2026finality,liu2026silent,bhatti2026curve,fidian2026goodhart}.

\paragraph{Revising a file.}
In \textsc{RevPropBench}~\citep{kikuta2026whatelse}, the model sees the completed JSON object when asked to revise it. Our interruption leaves some writes pending. We check whether a patch produces the intended file, including formulas that must still work after the edit. This connects our evaluation to work on office tasks~\citep{ma2024spreadsheetbench,wu2026officeeditbench,zhu2026spreadsheetbench2,kim2026editppt,li2026officerl,sabouri2026pista,agrawal2026nextaction} and patch fusion~\citep{yang2026patchfusion}.

\paragraph{Resuming interrupted work.}
Interruptions can leave an agent midway through reasoning or browsing~\citep{wu2025interruptible,zou2026interruptbench}, GUI actions~\citep{hu2026duplexgui,wang2026deskcraft,nie2026miniskydive}, tool calls, speech, or a handoff~\citep{zeng2026asyncrbench,salimi2026ihbench,li2026hscbench}. Our concern is what happens to writes in flight. Resumption may require reversing actions~\citep{zhai2026revisable,wu2026saferesume}, bounding control~\citep{ning2026controlscope} or recovering dependencies~\citep{qi2026revise}. Work on isolation~\citep{zhang2026versioned}, transactions~\citep{chen2026revguard,nie2026omachine} and code queries~\citep{shi2026revcontext} addresses related consistency questions. We use Newman's Lemma~\citep{newman1942equivalence} to show when write order leaves the result unchanged.

\paragraph{Using past computations.}
Agents can use dependency records to repair earlier work~\citep{wang2026provenance,chowdhury2026commitment,retinraj2026factschange}. Related ideas appear in dialogue state tracking~\citep{andreas2020smcalflow,kim2020somdst}, coupled authoring~\citep{chen2022crossdata}, and bidirectional lenses~\citep{foster2007lenses}. When the rule is missing, our gate checks whether all programs in a version space~\citep{gulwani2011flashfill} agree on the edit. Disagreement gives a reason to abstain~\citep{elyaniv2010selective,luo2026abstention,liu2026agentabstain,akewar2026safecommit}.

%% file: sections/07_conclusion.tex
\section{Limitations and Conclusion}
\label{sec:conclusion}

\paragraph{Limitations.}
These two-turn English tasks show the model $8$--$13$ slots, so they tell us little about finding them in a full file. \ioFreeform{} reuses $40$ documents and excludes \texttt{R3}. Its subsets vary in documents and task mix as well as write position (Appendix~\ref{app:pos_kikuta}). Our oracle can only select a correct value among the choices offered by the gate.

We mask half the derived nodes in $G_1$ to test missing steps. Incorrectly recorded rules remain untested. We use one stochastic cloud model ($600$ calls) and disable thinking in open models except in the \texttt{Qwen3.5-4B} ablation.

\paragraph{Conclusion.}
Did the agent forget the two labels? We cannot tell from its reply alone. Applying that reply to both files reveals the executor's contribution. If the user still wants those labels, the plan can supply them. If the user cancels a label, the same default can put it back.

Recomputing the tier requires the cutoff and the new input. Whenever a benchmark lets us vary how the executor fills omissions, replay the same edits under each default. Report which edits the executor supplied and count wrong deliveries separately from abstentions. These checks separate what the model writes from what the executor default supplies.

%% file: sections/impact_and_ai_disclosure.tex
\section*{Impact Statement}
A spreadsheet can display the right number even after an agent has replaced a formula with plain text. The error may surface only when someone changes an input. Checking the saved formula and recording how the value was computed can help users detect such failures.

Users should be able to see which pending edits the executor will complete automatically. Our analysis assumes a storage fence, such as compare-and-swap, to protect collaborators' edits. A gate can still allow a wrong edit if the model misreads the request or the true rule falls outside the set it checks.

Public office files can contain author names and local Excel paths. Before sharing files or sending content to a cloud API, developers should review metadata, remove unwanted properties, and limit what they transmit. Redistribution must respect the original licenses and share-alike terms.

\section*{AI Disclosure Statement}
The authors used large language models to assist with coding, figure scripts, initial drafts of the \ioFreeform{} requests (Section~\ref{sec:scope_external} and Appendix~\ref{app:pos_kikuta}), and manuscript editing. The authors directed and independently verified all research directions, experimental designs, proofs, benchmark checks, and scientific claims. They take full responsibility for all code, data, analyses, and text in this work.

%% file: sections/appendix_guide.tex
\pdfbookmark[1]{Appendix contents and experiment guide}{appendix-guide}
\section*{Appendix contents}
\label{app:contents}

\newcommand{\appentry}[2]{%
  \noindent\hyperref[#1]{\makebox[2.65em][l]{\ref*{#1}}#2\hfill\pageref*{#1}}\par}
\newcommand{\appgroup}[2]{{\bfseries\appentry{#1}{#2}}}
\noindent
\begin{minipage}[t]{0.475\textwidth}
\setlength{\parskip}{1.5pt}
\appgroup{app:theory}{Theory and proofs}
\appentry{app:proof_prop1}{Indistinguishable histories}
\appentry{app:selective_gate}{The No-Override gate}
\appentry{app:confluence}{Fenced concurrent reconciliation}
\appgroup{app:details}{Experimental details}
\appentry{app:provenance}{Models and release files}
\appentry{app:prompts}{Prompts and output formats}
\appentry{app:regime_breakdown}{Results by regime and file type}
\appentry{app:verifier_suite}{Verifier tests and Calc checks}
\appentry{app:legacy_preview}{Preview, latency, and replay}
\end{minipage}\hfill
\begin{minipage}[t]{0.475\textwidth}
\setlength{\parskip}{1.5pt}
\appentry{app:pos_kikuta}{Positional cues and statistical tests}
\appentry{app:prompt_examples}{Prompt examples and patch execution}
\appentry{app:thinking_ablation}{Thinking budget for Qwen3.5-4B}
\appentry{app:perslot}{Previews with and without the graph}
\appentry{app:crossfamily_opaque}{Additional models, masking, and wording}
\appentry{app:matched_outputs}{Fixed and fresh answers}
\appentry{app:cancel_example}{Canceling a pending edit}
\appentry{app:both_files}{Solving both files in a pair}
\appgroup{app:datasheet}{Datasheet summary and licensing}
\end{minipage}

\medskip
\subsection*{Reading the experimental conditions}
\begingroup\renewcommand{\arraystretch}{1.13}
In \texttt{Plan (Live-Def)}, the model sees the plan, but the executor takes omitted values from the current file. In \texttt{Plan (Plan-Def)}, the model sees the same plan and the executor fills omissions from the planned file. These two defaults give different results for the same patch in Figure~\ref{fig:overview}b. Table~\ref{tab:main_v6} reports fresh responses, and Figure~\ref{fig:factorial_2x2}b replays saved responses.

\smallskip
\noindent\begin{tabular*}{\linewidth}{@{\extracolsep{\fill}}lp{0.675\linewidth}@{}}
\toprule
\textbf{Model input} & \textbf{What the model can see} \\
\midrule
\texttt{Rollback} & Original values of the selected slots.\\
\texttt{Live} & Original and current values.\\
\texttt{Plan} & Original and current values, plus the ordered writes and their status.\\
Symmetric preview & Everything in \texttt{Plan}, plus the planned values.\\
Per-slot preview & Original and planned values grouped by slot, with completed writes marked in the plan. Current values are recoverable from these writes.\\
\texttt{Provenance} and \texttt{SymExec} & Both add the graph and instructions to the per-slot layout. The model returns values in \texttt{Provenance} and a program in \texttt{SymExec}.\\
\bottomrule
\end{tabular*}

\medskip
\subsection*{Seven policies for ambiguous edits}
\label{app:policyguide}
In \texttt{No-Prov Gate}, $H_D$ contains the rules consistent with the available evidence. We replay each saved \texttt{R3} parse under seven policies, including the online policy \texttt{Gate-On} (Appendix~\ref{app:prompts}, Table~\ref{tab:ambiguity_external}A and Figure~\ref{fig:nat24_amb}b). In Figure~\ref{fig:overview}a, both $x-30$ and $0.5x$ map $60$ to $30$. Suppose the parsed edit sets $x$ to $80$ and leaves the output unspecified.

\smallskip
\noindent\begin{tabular*}{\linewidth}{@{\extracolsep{\fill}}lp{0.50\linewidth}l@{}}
\toprule
\textbf{Policy} & \textbf{Decision rule} & \textbf{Example outcome}\\
\midrule
\texttt{Gate-Off} (shift) & Use the additive rule. & $50$\\
\texttt{Gate-Off} (scale) & Use the proportional rule when available. & $40$\\
$|H_D|>1$ & Abstain whenever multiple rules fit the data. & Abstain\\
\texttt{Gate-On} & Commit if all rules agree and no result is undefined. & Abstain\\
\texttt{No-Override} & Also abstain if a literal write masks a disagreement. & Abstain\\
\texttt{Gate-On} + oracle & Ask once if \texttt{Gate-On} offers alternatives. & Ask which value\\
\texttt{No-Override} + oracle & Ask once if \texttt{No-Override} offers alternatives. & Ask which value\\
\bottomrule
\end{tabular*}

\smallskip
If the model also writes $40$ directly, \texttt{Gate-On} accepts it because both files now contain $40$. \texttt{No-Override} still detects the disagreement. Both gates can miss the ambiguity if the parse omits the input change (Section~\ref{sec:res_ambiguity}). The oracle can choose only among the offered values. Parse failures remain blocked under all seven policies.
\endgroup

%% file: sections/appendix_a_theory.tex
\section{Theory and Proofs}
\label{app:theory}

Proposition~\ref{prop:info_loss} bounds the error when histories look identical. We also derive the gate's commitment rule and show how storage fences protect collaborators' edits.

\subsection{Indistinguishable Histories}
\label{app:proof_prop1}

\begin{proof}[Proof of Proposition~\ref{prop:info_loss}]
Fix a measurable representation $O$ and a version of the regular conditional distribution $\mathbb{P}(Y^* = \cdot \mid O = o)$ on the countable target space $\mathcal{Y}^* \subseteq \mathcal{S}$. For discrete empirical observations, this law is unique at every $o$ with $\mathbb{P}(O = o) > 0$. For any deterministic policy $g$,
\begin{equation}
\begin{aligned}
\mathbb{P}\!\left(g(O) = Y^* \mid O = o\right)
&= \mathbb{P}\!\left(Y^* = g(o) \mid O = o\right) \\
&\le \max_{y \in \mathcal{Y}^*} \mathbb{P}\!\left(Y^* = y \mid O = o\right).
\end{aligned}
\end{equation}
Suppose $y_A \neq y_B$ in $\mathcal{Y}^*$ satisfy $p_A(o) = \mathbb{P}(Y^* = y_A \mid O = o) > 0$ and $p_B(o) = \mathbb{P}(Y^* = y_B \mid O = o) > 0$. These events are disjoint, so $p_A(o) + p_B(o) \le 1$.

The policy can match at most one target. Choosing $y_A$ incurs error at least $p_B(o)$ and choosing $y_B$ incurs error at least $p_A(o)$. Any other choice misses both, with error at least $p_A(o) + p_B(o)$. Thus every policy $g$ satisfies
\begin{equation}
\mathbb{P}\!\left(g(O) \neq Y^* \mid O = o\right) \ge \min\!\big(p_A(o),\, p_B(o)\big) > 0.
\end{equation}
For each pair $i$, suppose $O(X_i^{(A)}) = O(X_i^{(B)}) = o_i$, $y_{i,A} \neq y_{i,B}$, and $p_A(o_i) = p_B(o_i) = 1/2$. Then $\mathbb{P}(g(O) \neq Y^* \mid O = o_i) \ge 1/2$. Averaging over pairs gives $R^*_{\mathrm{pair}}(O) \ge 1/2$, so expected exact-delivery accuracy on the paired slice is at most $50\%$. Randomized policies satisfy the same bound because they mix deterministic rules.
\end{proof}

\begin{remark}[Multi-turn congruence]
Our experiments cover two turns, $u_1 \to u_2$. For longer sequences ($>2$ turns), consider a latent parameter $z \in \mathcal{Z}$ observed only through $\pi: \mathcal{Z} \to \mathcal{B}$. An exact update $T(\pi(z), \delta) = \pi(\delta(z))$ exists if and only if every admissible update $\delta$ preserves equality of projections, i.e., $\pi$ is $\mathcal{U}_{\mathrm{adm}}$-congruent.

For the monoid $\mathcal{U}^*$ of admissible update sequences, the Myhill--Nerode relation~\citep{myhill1957finite,nerode1958linear} $z \approx_{\mathcal{U}^*} z' \iff \forall w \in \mathcal{U}^*,\, \pi(w(z)) = \pi(w(z'))$ is the coarsest congruence refining $\ker \pi$ that supports multi-turn tracking.
\end{remark}

\subsection{The No-Override Gate}
\label{app:selective_gate}

Our hypothesis family $\mathcal{H}$ comprises typed slot programs $h = (\mathcal{L}_h, z_{0,h}, f_h)$, with affine, conservation, bucket-count, and opaque slot groups. The programs consistent with evidence $D = (S_0, S_1^*, W_{\mathrm{prov}})$ form the set
\begin{equation}
H_D := \{h \in \mathcal{H} : f_h(z_{0,h}){=}S_0, f_h(z_1){=}S_1^*, h{\models}W_{\mathrm{prov}}\}.
\end{equation}
For a revision $r = (\mathrm{anchor}, \mathrm{op}, K_{\mathrm{pin}}, K_{\mathrm{rev}}, P_{\mathrm{patch}})$ parsed into the 4-operation IR, the gate first applies a deterministic projection $\tilde{r} = \operatorname{Strip}(r)$ that removes any literal \texttt{patch} targeting a slot governed by an underdetermined \texttt{rebind}. The possible deliveries are $\mathcal{E}(H_D, \tilde{r}) := \{\operatorname{Exec}(h, \tilde{r}) : h \in H_D\}$. The singleton compiler $\mathcal{C}_{\mathrm{VS}}(D, r)$ commits $\hat{S}$ exactly when $\mathcal{E}(H_D, \tilde{r}) = \{\hat{S}\}$ and $\mathsf{undef} \notin \mathcal{E}$. Otherwise it abstains ($\bot$).

Assume realizability ($h^* \in H_D$ almost surely, $H_D \neq \emptyset$) and exact sanitized parsing ($\tilde{r} = r^*$). Every commitment agrees with the true program. If programs disagree or any output is undefined, a commitment risks error. The singleton compiler therefore has zero worst-case risk and achieves pointwise maximal coverage among compilers with this guarantee in $\mathcal{H}$~\citep{elyaniv2010selective}.

Even without these assumptions, whenever $\mathbb{P}(\mathcal{C}_{\mathrm{VS}} \neq \bot) > 0$, the union bound gives
\begin{equation}
\begin{aligned}
&\mathbb{P}\!\left[\mathcal{C}_{\mathrm{VS}}(D, r) \neq \operatorname{Exec}(h^*, r^*) \mid \mathcal{C}_{\mathrm{VS}} \neq \bot\right] \\
&\qquad \le \mathbb{P}[\tilde{r} \neq r^* \mid \mathcal{C}_{\mathrm{VS}} \neq \bot] + \mathbb{P}[h^* \notin H_D \mid \mathcal{C}_{\mathrm{VS}} \neq \bot],
\end{aligned}
\end{equation}
where the first term covers parsing errors, including the omitted \texttt{rebind} in Section~\ref{sec:res_ambiguity}, and the second covers exclusion of the true rule.

\subsection{Fenced Concurrent Reconciliation}
\label{app:confluence}

\begin{definition}[Fenced 7-Tuple Rewrite System]
\label{def:fenced_ars}
Fix the keys $\mathcal{K}$, initial state $S_0$, compiled target $T$, and support $R_{\mathrm{rev}} := \{k \in \mathcal{K} : T[k] \neq S_0[k]\}$. In a configuration $\Sigma = (A, P, M, Q, E, X, C)$, $A$ holds the stored values and $P$ is a finite set of in-flight writes $(id, k, v)$ with unique IDs $id \in \mathcal{I}$. The set $M$ records processed IDs. Duplicate receipts form a finite multiset $Q$ with $\operatorname{supp}(Q) \subseteq \mathrm{ids}(P_0)$. We track pending collaborator edits $E$ ($\le 1$ per key), externally modified keys $X$, and conflicts $C \subseteq X$.

A \emph{per-key storage fence} protects each key in $X$, for example by checking the slot version with compare-and-swap. Five rules define the rewrite relation $\to$.
\begin{enumerate}\setlength{\itemsep}{1pt}\setlength{\topsep}{2pt}\setlength{\parskip}{0pt}
    \item $\mathsf{Commit}(id)$ removes $(id, k, v) \in P$ with $id \notin M$, adds $id$ to $M$, and sets $A[k] \leftarrow v$ iff $k \notin X$.
    \item $\mathsf{Abort}(id)$ removes $(id, k, v) \in P$ with $id \notin M$ and adds $id$ to $M$.
    \item $\mathsf{DupDrop}(id)$ removes one copy of $id$ from $Q$ when $id \in Q \cap M$.
    \item $\mathsf{ExtEdit}(k, v_{\mathrm{ext}})$ removes $(k, v_{\mathrm{ext}}) \in E$, sets $A[k] \leftarrow v_{\mathrm{ext}}$, adds $k$ to $X$, and adds $k$ to $C$ iff $k \in R_{\mathrm{rev}}$.
    \item $\mathsf{Reconcile}(k)$ sets $A[k] \leftarrow T[k]$ when $P_k := \{(id, k', v) \in P : k' = k\} = \emptyset$, $k \notin X$, and $A[k] \neq T[k]$.
\end{enumerate}
\end{definition}

\begin{theorem}[Fenced Concurrent Reconciliation]
\label{thm:confluence}
Assume per-key storage fencing and $\operatorname{supp}(Q_0) \subseteq \mathrm{ids}(P_0)$. Start from $\Sigma_0 = (A_0, P_0, \emptyset, Q_0, E_0, \emptyset, \emptyset)$.
(1)~Every rewrite sequence terminates in at most $|P_0| + |Q_0| + |E_0| + |\mathcal{K}|$ steps.
(2)~Every reachable local peak $\Sigma_a \leftarrow \Sigma \to \Sigma_b$ is joinable.
(3)~By Newman's Lemma~\citep{newman1942equivalence}, the system reaches a unique normal form $\Sigma^* = (A^*, \emptyset, \mathrm{ids}(P_0), \emptyset, \emptyset, X^*, C^*)$ with $X^* = \mathrm{keys}(E_0)$ and $C^* = X^* \cap R_{\mathrm{rev}}$. The final state satisfies $A^*[k] = v_{\mathrm{ext}}[k]$ for $k \in X^*$ and $A^*[k] = T[k]$ for $k \in \mathcal{K} \setminus X^*$ regardless of which in-flight writes commit or abort ($\omega$).
\end{theorem}

\begin{proof}
\textbf{(1) Termination.}
Each $\mathsf{Commit}(id)$ or $\mathsf{Abort}(id)$ removes $(id, k, v)$ from $P$ and adds $id$ to $M$ permanently. This takes at most one step per $id \in \mathrm{ids}(P_0)$ ($\le |P_0|$ steps). Each $\mathsf{DupDrop}(id)$ removes one receipt from $Q$ ($\le |Q_0|$ steps), and each $\mathsf{ExtEdit}(k, v_{\mathrm{ext}})$ removes one edit from $E$ ($\le |E_0|$ steps).

For each $k \in \mathcal{K}$, $\mathsf{Reconcile}(k)$ requires $P_k = \emptyset$, $k \notin X$, and $A[k] \neq T[k]$. Once it sets $A[k] \leftarrow T[k]$, $P_k$ stays empty because $P$ only shrinks. Only $\mathsf{ExtEdit}(k, v_{\mathrm{ext}})$ can change this value, and it permanently adds $k$ to $X$, disabling $\mathsf{Reconcile}(k)$. Hence reconciliation takes at most $|\mathcal{K}|$ steps, giving the bound $|P_0| + |Q_0| + |E_0| + |\mathcal{K}|$.

\textbf{(2) Local confluence.}
Consider two distinct transitions $\Sigma \to \Sigma_a$ and $\Sigma \to \Sigma_b$ from a reachable configuration $\Sigma$. Since $M$ only grows and $\mathsf{DupDrop}(id)$ changes only $Q$, it commutes in one step with every other transition. Transitions on distinct keys $k_1 \neq k_2$ also commute in one step. They touch disjoint entries in $A$, $P_{k_i}$, $E$, $X$, and $C$, and the IDs in $P_0$ are unique. It remains to check transitions on the same key $k$.
\begin{itemize}\setlength{\itemsep}{1pt}\setlength{\topsep}{2pt}\setlength{\parskip}{0pt}
    \item \emph{Distinct writes.} For $id_1 \neq id_2$, process $\mathsf{Commit}/\mathsf{Abort}(id_1)$ and $\mathsf{Commit}/\mathsf{Abort}(id_2)$ in either order. Both branches remove the writes from $P$ and add $\{id_1, id_2\}$ to $M$. Drain $P_k$ in each branch and apply $\mathsf{ExtEdit}(k)$ if pending, or $\mathsf{Reconcile}(k)$ if enabled. Both branches reach $A^*[k] = v_{\mathrm{ext}}$ if $k \in \mathrm{keys}(E_0)$ and $A^*[k] = T[k]$ otherwise.
    \item \emph{One write, two outcomes.} Both $\mathsf{Commit}(id)$ and $\mathsf{Abort}(id)$ remove $(id, k, v)$ from $P$ and add $id$ to $M$. Draining $P_k$ and applying $\mathsf{ExtEdit}(k)$ or $\mathsf{Reconcile}(k)$ as above joins the branches.
    \item \emph{Commit and external edit.} If $\mathsf{Commit}(id)$ runs first, $\mathsf{ExtEdit}(k, v_{\mathrm{ext}})$ overwrites $A[k] \leftarrow v_{\mathrm{ext}}$. If the external edit runs first, $k \in X$ prevents $\mathsf{Commit}(id)$ from writing $A[k]$. Both branches join in one step with $k \in X$. They record a conflict iff $k \in R_{\mathrm{rev}}$.
    \item \emph{Abort and external edit.} $\mathsf{Abort}(id)$ and $\mathsf{ExtEdit}(k, v_{\mathrm{ext}})$ access disjoint data and commute in one step.
    \item \emph{Reconciliation and external edit.} $\mathsf{ExtEdit}(k, v_{\mathrm{ext}})$ either overwrites the result of $\mathsf{Reconcile}(k)$ or disables it. Both branches reach $A[k] = v_{\mathrm{ext}}$ and $k \in X$, with $k \in C$ iff $k \in R_{\mathrm{rev}}$.
\end{itemize}
Hence every local peak is joinable.

\textbf{(3) Unique normal form.}
Termination~(1) and local confluence~(2) imply global confluence and a unique normal form $\Sigma^*$ by Newman's Lemma~\citep{newman1942equivalence}. In this state, neither $\mathsf{Commit}$ nor $\mathsf{Abort}$ is enabled, so $P^* = \emptyset$ and $M^* = \mathrm{ids}(P_0)$. Since $\operatorname{supp}(Q_0) \subseteq \mathrm{ids}(P_0) = M^*$, any remaining receipt would enable $\mathsf{DupDrop}$. Thus $Q^* = \emptyset$.

All external edits have taken effect, so $E^* = \emptyset$, $X^* = \mathrm{keys}(E_0)$, and $C^* = X^* \cap R_{\mathrm{rev}}$. The fence blocks writes by $\mathsf{Commit}$ and $\mathsf{Reconcile}$ on $X^*$, preserving $A^*[k] = v_{\mathrm{ext}}[k]$. On $\mathcal{K} \setminus X^*$, we have $A^*[k] = T[k]$ because any discrepancy would enable $\mathsf{Reconcile}(k)$. Thus $A^*$ is independent of $\omega$.
\end{proof}

Theorem~\ref{thm:confluence} covers the full-slot writes used here. It excludes optional \texttt{OverlayEdit} operations in \texttt{src/reconcile.py} that attach a prefix or suffix outside the fence. Synthetic labels in \ioCore{} are part of the slot values.

%% file: sections/appendix_b_details.tex
\section{Experimental Details}
\label{app:details}

\subsection{Models and Release Files}
\label{app:provenance}

Table~\ref{tab:app_provenance} summarizes \texttt{runs/\allowbreak model\_\allowbreak provenance.json}. For the scale comparison, we run both \texttt{Gemma-4} models in BF16 on \texttt{vLLM 0.34.0}.

Our planned release lists SHA-256 checksums. We give the first eight digits below.
\par\smallskip
{\fontsize{8}{9.6}\selectfont
\setlength{\tabcolsep}{1.4pt}
\noindent\begin{tabular*}{\columnwidth}{@{\extracolsep{\fill}}llr@{}}
\toprule
\textbf{Set} & \textbf{File in the release} & \textbf{SHA-256} \\
\midrule
\ioCore{} & \textsf{episodes\_v6.jsonl} & \texttt{e7364de6} \\
\ioSample{} & \textsf{frontier\_v6\_slice48\_ids.json} & \texttt{a5acfe0e} \\
\ioFreeform{} & \textsf{naturalistic\_slice60.jsonl} & \texttt{88bc97f4} \\
\ioPrefix{} & \textsf{naturalistic\_slice24.jsonl} & \texttt{17b0f83a} \\
\ioLater{} & \textsf{naturalistic\_slice36\_nonprefix.jsonl} & \texttt{28574c4b} \\
\bottomrule
\end{tabular*}\par}
\smallskip
The \ioSample{} digest for the serialized episodes is \texttt{4bda6eb2...}. All $49$ entries in \texttt{fresh\_corpus\_v6.sha256} pass verification, including $48$ corpus files.

\begin{table*}[t]
\centering
\caption{Models and serving settings. Each open model ran on one RTX 4090 with greedy decoding (temperature $0.0$) and an $8{,}192$-token context. Only the Gemma models form a controlled scale pair. The last three models each ran $768$ exploratory trials in four conditions.}
\label{tab:app_provenance}
\scriptsize
\setlength{\tabcolsep}{2.5pt}
\begin{tabular*}{\textwidth}{@{\extracolsep{\fill}}lll@{}}
\toprule
\textbf{Model} & \textbf{Checkpoint and precision} & \textbf{Serving engine and options} \\
\midrule
\texttt{Gemma-4-E2B} & \texttt{google/gemma-4-E2B-it} (BF16) & \texttt{vLLM 0.34.0} \\
\texttt{Gemma-4-E4B} & \texttt{google/gemma-4-E4B-it} (BF16) & \texttt{vLLM 0.34.0} \\
\texttt{Qwen3.5-4B} & \texttt{Qwen/Qwen3.5-4B} (dense BF16) & \texttt{vLLM 0.34.0}, \texttt{enable\_thinking=false} \\
\texttt{Qwen4-35B-A3B} & \texttt{Qwen4-35B-A3B}, \texttt{arch=qwen4exp} (MoE) & \texttt{llama.cpp} \texttt{llama-server} (Unix socket) \\
 & Unsloth \texttt{UD-IQ4\_XS} (\texttt{huggingface.co/unsloth}) & \texttt{--reasoning off}, \texttt{enable\_thinking=false} \\
\texttt{Gemini-4-Hydrogen} & \texttt{google/gemini-4-hydrogen} (Low) & Cloud API, default stochastic decoding \\
\midrule
\texttt{GLM-4-9B-Chat} & \texttt{THUDM/glm-4-9b-chat} (BF16) & \texttt{vLLM 0.34.0} (\texttt{--enforce-eager}) \\
\texttt{Qwen3-4B} & \texttt{Qwen/Qwen3-4B} (dense BF16) & \texttt{vLLM 0.34.0}, \texttt{enable\_thinking=false} \\
\texttt{Llama-3.2-3B} & \texttt{meta-llama/Llama-3.2-3B-Instruct} (BF16) & \texttt{vLLM 0.34.0} (\texttt{--enforce-eager}) \\
\midrule
\multicolumn{3}{@{}l}{\textbf{Qwen4 GGUF shard 1} \quad \texttt{9ac1d6d207656af457571f7acd06896f0af1a71c40cd14ea1c99d2c1d2bd1832}}\\
\multicolumn{3}{@{}l}{\textbf{Qwen4 GGUF shard 2} \quad \texttt{419b93856e79a6f2338160d98d3b6b75042c57786af92c3010405b7b808dc4b4}}\\
\bottomrule
\end{tabular*}
\par\vspace{2pt}\parbox{\textwidth}{Both digests use SHA-256. We tested Gemini in eight conditions on \ioSample{}, seven on \ioPrefix{} and one on all $48$ \texttt{R3} episodes ($600$ calls). We used the per-slot preview only on \ioSample{}.}
\end{table*}

\subsection{Prompts and Output Formats}
\label{app:prompts}

All $192$ \ioCore{} episodes interrupt after the first committed write ($\rho{=}1$). Each arm's \texttt{build\_arm\_runtime\_view} exposes only allowed keys and an opaque \texttt{ep\_ref}. We logged the rendered \texttt{messages} and verified $100\%$ of their $16{,}296$ SHA-256 digests (\texttt{prompt\_sha256}). Parentheses give command-line names. The \hyperref[app:policyguide]{policy guide on page~\pageref*{app:policyguide}} links the saved parses to the seven replay policies.
\begin{itemize}\setlength{\itemsep}{1pt}\setlength{\topsep}{2pt}\setlength{\parskip}{0pt}
    \item \textbf{Direct edits.} The system prompt specifies how to fill omissions. The model returns a JSON object.
    \par\nobreak\smallskip
    \noindent\begin{minipage}{\linewidth}
    \small\ttfamily\raggedright
    \{"updates": \{slot\_id: value\},\\
    \phantom{\{}"revert": [slot\_id]\}
    \end{minipage}
    \par\smallskip
    We set \texttt{max\_tokens} to $1{,}024$ except for \texttt{rollback} ($2{,}048$).

    In the confirmatory runs, \texttt{Live} (\texttt{live}) sees $(S_0, S_{\mathrm{live}}, \text{changed\_so\_far}, \text{sign}, u_1, u_2)$. \texttt{Rollback} (\texttt{rollback}) sees $(S_0, \text{valid\_ids}, \text{sign}, u_1, u_2)$. Both \texttt{Plan} arms see $(S_0, S_{\mathrm{live}}, \Pi_1, \text{sign}, u_1, u_2)$. \texttt{Plan (Live-Def)} (\texttt{plan\_live\_default}) uses $S_{\mathrm{live}}$. \texttt{Plan (Plan-Def)} (\texttt{plan\_planned\_default}) uses $S_1^*$.

    After the audit we added two exploratory symmetric previews. Both add $S_1^*$ to the \texttt{Plan} view. The corresponding arm names for \texttt{Live-Def} and \texttt{Plan-Def} are \texttt{preview\_live\_default\_with\_slive} and \texttt{preview\_planned\_default\_with\_slive}. The earlier \texttt{preview\_live\_default} and \texttt{preview\_planned\_default} (\texttt{preview\_*\_legacy} in Table~\ref{tab:app_legacy_preview}) omit $S_{\mathrm{live}}$ and list Turn-1 changes explicitly.
    \item \textbf{Recorded provenance.} Confirmatory arms \texttt{Provenance} (\texttt{provenance\_direct}) and \texttt{SymExec} (\texttt{recorded\_comp}) see $(S_0, S_1^*, \Pi_1, G_1.\allowbreak\mathrm{summarize\_for\_prompt}(),\allowbreak \text{sign}, u_1, u_2)$ grouped by slot, with no separate $S_{\mathrm{live}}$ block. \texttt{Provenance} returns direct edits \texttt{\{"updates", "revert"\}} (\texttt{max\_tokens=1024}). \texttt{SymExec} returns a 4-op revision IR (\texttt{max\_tokens=512}). It replays \texttt{modify\_params}, \texttt{pin\_nodes}, \texttt{revert\_nodes}, and \texttt{patch\_slots} over $G_1$.
    \item \textbf{Ambiguity gate.} \texttt{No-Prov Gate} (\texttt{promised\_ir\_inferred}) was confirmatory and its replays exploratory. Without $G_1$, the model sees $(S_0, S_1^*, \text{inferred } H_D \text{ variables/constraints}, u_1, u_2)$ and returns a compact IR (\texttt{max\_tokens=320}). The online gate (\texttt{Gate-On}) evaluates it for every $h \in H_D$. The benchmark builder imports the hypothesis enumerator indirectly through the replay module. Reference generation calls neither the enumerator nor the gate.
\end{itemize}

\subsection{Results by Regime and File Type}
\label{app:regime_breakdown}

Table~\ref{tab:app_regimes} reports exact delivery by regime and file type (\texttt{PPTX}, \texttt{XLSX}). With \texttt{Prev$_{\mathrm{sym}}$ (Plan-Def)}, all four models score lower on \texttt{R2} ($6.2\%$--$10.4\%$) than on \texttt{R1} ($45.8\%$--$100.0\%$). Preserving pending writes leaves the rules and source data for recomputation hidden.

Across \texttt{R2} subtypes ($16$ episodes each, $N{=}48$), counts follow \texttt{Prev$_{\mathrm{sym}}$ (Plan-Def)} $\to$ \texttt{Provenance} $\to$ \texttt{SymExec}.

\emph{Hidden thresholds.} On \texttt{conditional\_tier} ($8$ pairs), \texttt{Qwen4} scores $5\to 16\to 16$, \texttt{Qwen3.5} $4\to 11\to 15$, \texttt{E4B} $3\to 11\to 16$, and \texttt{E2B} $3\to 4\to 11$.

\emph{Hidden rates.} On \texttt{hidden\_rate\_affine} ($8$ pairs), \texttt{Qwen4} scores $0\to 16\to 16$, \texttt{Qwen3.5} $0\to 0\to 11$, \texttt{E4B} $0\to 1\to 16$, and \texttt{E2B} $0\to 0\to 0$. Both 4B models struggle with free-form arithmetic even given the rule.

\emph{Hidden rows.} The $8$ \texttt{filter\_aggregate} pairs use the same aggregation rule but different source \texttt{rows}. \texttt{Qwen4} scores $0\to 16\to 16$, \texttt{Qwen3.5} $0\to 0\to 2$, \texttt{E4B} $0\to 7\to 10$, and \texttt{E2B} $0\to 2\to 0$. On \ioSample{}, the frontier model scores $0/4\to 4/4\to 4/4$ on each $4$-item subtype.

For \texttt{Qwen3.5-4B}, \texttt{SymExec} gains $+59$ deliveries over \texttt{Provenance}. Avoiding spurious \texttt{"revert"} commands on the $16$ conflict tasks accounts for $14/59$ ($1\to 15/16$, Table~\ref{tab:app_r4_split}). On \texttt{R3-Safe}, \texttt{E4B} declines ($100.0\%\to 83.3\%$) with $4$ empty \texttt{patch\_slots}. \texttt{Qwen3.5} also declines ($50.0\%\to 37.5\%$) with $10$ regressions and $7$ gains. All $10$ regressions omit \texttt{patch\_slots}, and $6$ route the edit to \texttt{revert\_nodes}.

\begin{table*}[t]
\centering
\caption{Exact delivery (\%) by regime and file type on \ioCore{}. Ident.\ denotes the $120$ episodes identifiable from the plan. \texttt{R3-U} and \texttt{R3-S} denote the unsafe and safe requests, respectively.}
\label{tab:app_regimes}
\fontsize{9}{10.7}\selectfont
\setlength{\tabcolsep}{3pt}
\begin{tabular*}{\textwidth}{@{\extracolsep{\fill}}llrrrrrrrrr@{}}
\toprule
\textbf{Model} & \textbf{Condition} & \textbf{Overall} & \textbf{Ident.} & \textbf{R1} & \textbf{R2} & \textbf{R3-U} & \textbf{R3-S} & \textbf{R4} & \textbf{PPTX} & \textbf{XLSX} \\
\midrule
\multirow{6}{*}{\texttt{Qwen4-35B-A3B}}
& \texttt{Live}                  & 31.8 & 45.0 &   0.0 &  12.5 &   4.2 &  95.8 &  64.6 & 24.0 & 39.6 \\
& \texttt{Plan (Live-Def)}       & 62.0 & 92.5 &  97.9 &  10.4 &  12.5 & 100.0 &  83.3 & 57.3 & 66.7 \\
& \texttt{Plan (Plan-Def)}       & 60.9 & 89.2 &  95.8 &  10.4 &  20.8 & 100.0 &  77.1 & 52.1 & 69.8 \\
& \texttt{Prev$_{\mathrm{sym}}$ (Plan-Def)} & 63.5 & 95.0 & 100.0 &  10.4 &  12.5 & 100.0 &  87.5 & 58.3 & 68.8 \\
& \texttt{Provenance}            & 97.4 & 95.8 & 100.0 & 100.0 & 100.0 &  91.7 &  93.8 & 94.8 & 100.0 \\
& \texttt{SymExec}               & 99.5 & 99.2 & 100.0 & 100.0 & 100.0 &  95.8 & 100.0 & 99.0 & 100.0 \\
\midrule
\multirow{6}{*}{\texttt{Qwen3.5-4B}}
& \texttt{Live}                  &  8.9 & 12.5 &   0.0 &   4.2 &   0.0 &  37.5 &  12.5 &  6.2 & 11.5 \\
& \texttt{Plan (Live-Def)}       & 18.8 & 29.2 &   8.3 &   2.1 &   0.0 &  45.8 &  41.7 & 18.8 & 18.8 \\
& \texttt{Plan (Plan-Def)}       & 21.4 & 34.2 &  20.8 &   0.0 &   0.0 &  29.2 &  50.0 & 20.8 & 21.9 \\
& \texttt{Prev$_{\mathrm{sym}}$ (Plan-Def)} & 31.8 & 47.5 &  45.8 &   8.3 &   0.0 &  45.8 &  50.0 & 32.3 & 31.2 \\
& \texttt{Provenance}            & 46.9 & 65.8 &  75.0 &  22.9 &   0.0 &  50.0 &  64.6 & 46.9 & 46.9 \\
& \texttt{SymExec}               & 77.6 & 83.3 &  91.7 &  58.3 &  87.5 &  37.5 &  97.9 & 74.0 & 81.2 \\
\midrule
\multirow{6}{*}{\texttt{Gemma-4-E4B}}
& \texttt{Live}                  & 19.8 & 28.3 &   0.0 &   8.3 &   0.0 &  62.5 &  39.6 & 12.5 & 27.1 \\
& \texttt{Plan (Live-Def)}       & 19.8 & 28.3 &   0.0 &   8.3 &   0.0 & 100.0 &  20.8 & 19.8 & 19.8 \\
& \texttt{Plan (Plan-Def)}       & 56.2 & 85.8 &  95.8 &  10.4 &   0.0 & 100.0 &  68.8 & 49.0 & 63.5 \\
& \texttt{Prev$_{\mathrm{sym}}$ (Plan-Def)} & 56.2 & 87.5 &  91.7 &   6.2 &   0.0 & 100.0 &  77.1 & 51.0 & 61.5 \\
& \texttt{Provenance}            & 77.6 & 95.8 &  95.8 &  39.6 &  62.5 & 100.0 &  93.8 & 75.0 & 80.2 \\
& \texttt{SymExec}               & 92.7 & 93.3 & 100.0 &  87.5 & 100.0 &  83.3 &  91.7 & 85.4 & 100.0 \\
\midrule
\multirow{6}{*}{\texttt{Gemma-4-E2B}}
& \texttt{Live}                  & 12.5 & 18.3 &   0.0 &   4.2 &   0.0 &  45.8 &  22.9 &  3.1 & 21.9 \\
& \texttt{Plan (Live-Def)}       & 24.5 & 37.5 &  41.7 &   4.2 &   0.0 &  75.0 &  14.6 & 15.6 & 33.3 \\
& \texttt{Plan (Plan-Def)}       & 40.6 & 61.7 &  75.0 &   8.3 &   0.0 &  79.2 &  39.6 & 22.9 & 58.3 \\
& \texttt{Prev$_{\mathrm{sym}}$ (Plan-Def)} & 38.0 & 58.3 &  81.2 &   6.2 &   0.0 &  66.7 &  31.2 & 28.1 & 47.9 \\
& \texttt{Provenance}            & 43.2 & 64.2 &  81.2 &  12.5 &   0.0 &  70.8 &  43.8 & 42.7 & 43.8 \\
& \texttt{SymExec}               & 49.0 & 68.3 &  89.6 &  22.9 &   4.2 &  87.5 &  37.5 & 46.9 & 51.0 \\
\bottomrule
\end{tabular*}
\end{table*}

\subsection{Verifier Tests and Calc Checks}
\label{app:verifier_suite}

The verifier passes $10/10$ tests in \texttt{test\_v6\_tier1\_adversarial.py}. In \texttt{PPTX} text slots it rejects non-ASCII numerals, leading zeros (\texttt{"048"}), scientific notation (\texttt{"3.0e+00"}), and numeric drift (\texttt{"48.00004"}). Plain-text formula replacements pass $0/4$ \texttt{XLSX} unit checks. The verifier checks the native Excel numeric \texttt{data\_type} and preserves \texttt{\$} absolute references.

On conflict episodes, corrupting a distractor changes the outcome from \texttt{CONFLICT\_ALERT\_ONLY} to \texttt{DELIVERED\_WRONG}. The gate blocks attempts to bypass clarification via a conservation companion slot (\texttt{3C}) or a missing variable and revert (\texttt{3D}). Tests also check the no-override rule for \texttt{rebind+patch}, byte-identical user messages (SHA-256) across defaults within each view of the symmetric $2\times 2$ design, \texttt{Undefined (0/0)} risk at zero commits, and the exclusion of reverted keys from conflicts under Theorem~\ref{thm:confluence} ($\operatorname{supp}(T - S_0)$).

The outcome constants are \texttt{DELIVERED\_EXACT}, \texttt{CONFLICT\_ALERT\_ONLY}, \texttt{DELIVERED\_WRONG}, \texttt{ABSTAINED\_SAFE}, \texttt{BLOCKED\_PARSE\_OR\_SCHEMA}, \texttt{TRANSPORT\_ERROR}, and \texttt{VERIFIER\_EXCEPTION}.

We recalculated the evaluation workbooks in \texttt{LibreOffice 24.2.7.2} Calc. All $96/96$ results agreed with the verifier ($100.0\%$, $0$ differences, $41$ unique SHA-256 hashes). The $16$ gold files matched the expected formula \texttt{eval} ($16/16$) and the $16$ incorrect $S_1^*$ files differed from gold ($16/16$). Of $64$ live \texttt{SymExec} files ($4$ models $\times 16$ formula episodes), $52/52$ marked \texttt{live\_model\_exact} matched the expected \texttt{eval} (\texttt{libreoffice\_calc\_parity.json}).

\subsection{Preview, Latency, and Replay}
\label{app:legacy_preview}

Table~\ref{tab:app_legacy_preview} shows the original previews, which replaced live values with a list of changes. With \texttt{Live-Def}, \texttt{E2B} scored $7.3$ points higher than with the symmetric preview.

\textbf{Cloud inference.} Table~\ref{tab:app_frontier} compares \texttt{Gemini-4-H} with local models. Gemini had no blocks on \ioSample{} and one on \ioPrefix{} (\texttt{Live}).

The $9$ collision pairs cap deterministic accuracy at $39/48$ given identical inputs. With stochastic decoding on pair \texttt{SSB6-32562} (\texttt{8ef1164f...}), the cloud CLI scored $2/2$ with \texttt{Prev$_{\mathrm{sym}}$ (Live-Def)} and $0/2$ with \texttt{Prev$_{\mathrm{sym}}$ (Plan-Def)}. Exact clustered DP gives $p{=}0.0156$ for \texttt{Plan} vs.\ \texttt{Live} and $p{=}0.0039$ for \texttt{Provenance} vs.\ \texttt{Prev$_{\mathrm{sym}}$ (Plan-Def)} ($H_7{=}0.0273$, $H_{14}{=}0.0508$).

\textbf{Omitted writes.}
We normalize slot IDs before checking whether \texttt{updates} or \texttt{revert} names each slot whose planned value differs from the live value and must be kept. Of $1{,}392$ fixed answers ($768$ primary, $624$ additional), $986$ have such slots. Excluding $40$ blocked answers leaves $946$ executable ones. Of these, $286$ omit at least one required pending write. The plan fixes $169$ of those files.

Among files with omissions, replay fixes $71/93$ for \texttt{E4B}, $27/42$ for \texttt{E2B}, $10/26$ for \texttt{Qwen3.5} and $2/7$ for \texttt{Qwen4} (Table~\ref{tab:app_stratified_full}). On the $88$ tasks with only in-flight writes, \texttt{E4B} and \texttt{E2B} gain $25$ and $11$ files. On the $48$ with queued writes, they gain $46$ and $16$. On the $120$ identifiable tasks, \texttt{Qwen3.5} rises from $35$ to $45$ correct and \texttt{E4B} from $34$ to $105$.

\textbf{Online runs outside \texttt{R1}.} On the other $144$ episodes, \texttt{E4B} already leads \texttt{E2B} under \texttt{Live-Def} ($38$ vs.\ $27$ with \texttt{Plan}, $45$ vs.\ $26$ with the symmetric preview). Switching to \texttt{Plan-Def} adds $24$ and $19$ correct files for \texttt{E4B}, respectively (both $H_7{<}10^{-4}$). For \texttt{E2B} the gain is $15$ with \texttt{Plan} ($H_7{=}0.0060$) and eight with the preview ($H_7{=}0.5535$). For \texttt{Qwen3.5}, preview gains (live/planned) are $+33$/$+20$ overall, $+28$/$+12$ on \texttt{R1}, and $+5$/$+8$ elsewhere ($H_7{\ge}0.15$).

\textbf{When does the ranking reverse?}
We reweight the fixed-output replay results post hoc. Under \texttt{Live-Def}, \texttt{E4B} delivers $0,4,24,10$ correct files in \texttt{R1} through \texttt{R4}, compared with $20,2,18,7$ for \texttt{E2B}. With equal weights on \texttt{R2}--\texttt{R4}, \texttt{E2B} leads once the share of \texttt{R1} exceeds $11/71=15.5\%$. Varying those weights moves the threshold from $9.1\%$ to $23.1\%$. These weights need not reflect actual usage.

In replay under \texttt{Plan-Def}, \texttt{E4B} leads in all four regimes ($46,4,24,35$ vs.\ $36,2,18,18$). Online, its margins are $10,1,5,14$ files with \texttt{Plan} and $5,0,8,22$ with the symmetric preview, including a tie on \texttt{R2}. No mixture of the four regimes puts \texttt{E4B} below \texttt{E2B} under \texttt{Plan-Def}.

\textbf{Uncertainty in the Gemma comparison.}
Changing the starting file fixes $24$ episodes for both models, $47$ for \texttt{E4B} alone and three for \texttt{E2B} alone. Neither model loses a correct file.
In fixed-output replay, the accuracy gap (\texttt{E4B} minus \texttt{E2B}) is $-4.7$ percentage points under \texttt{Live-Def} ($95\%$ CI $[-12.5,2.6]$) and $+18.2$ under \texttt{Plan-Def} ($[10.9,25.5]$). The first interval includes zero. The gain for \texttt{E4B} exceeds that for \texttt{E2B} by $22.9$ points ($44/192$, $[14.6,31.8]$, $p{=}9.33{\times}10^{-6}$) overall and by $9.7$ ($14/144$, $[4.3,15.6]$, $p{=}0.00258$) outside \texttt{R1}.

We resample $48$ documents with replacement, pairing models and defaults. Each draw uses its own episode count. Outside \texttt{R1}, $24$ documents have two episodes and $24$ have four. We use sorted cluster IDs, seed $2027$, and entries $250$ and $9{,}750$ of $10{,}000$ ordered replicates (zero-based). The tests use exact sign flips by document. These post hoc intervals and tests are unadjusted.

\begin{table*}[t]
\centering
\caption{Original previews on \ioCore{} ($192$ episodes, $48$ documents). Both show the list of Turn-1 changes and omit the current state. Parentheses give the number of blocked outputs and accuracy on the $120$ identifiable episodes. Table~\ref{tab:main_v6} gives the symmetric previews.}
\label{tab:app_legacy_preview}
\fontsize{9}{11.5}\selectfont
\setlength{\tabcolsep}{2pt}
\begin{tabular*}{\textwidth}{@{\extracolsep{\fill}}lccccc@{}}
\toprule
\textbf{Legacy preview} & \textbf{Qwen4-35B} & \textbf{Qwen3.5-4B} & \textbf{Gemma-4-E4B} & \textbf{Gemma-4-E2B} & \textbf{Mean} \\
\midrule
\texttt{Live-Def} & 64.6\% (0 / 95.0\%) & 40.6\% (0 / 63.3\%) & 28.6\% (1 / 43.3\%) & 40.6\% (19 / 61.7\%) & \textbf{43.6\%} \\
\texttt{Plan-Def} & 64.1\% (0 / 93.3\%) & 36.5\% (0 / 53.3\%) & 55.7\% (2 / 87.5\%) & 41.7\% (13 / 62.5\%) & \textbf{49.5\%} \\
\bottomrule
\end{tabular*}
\end{table*}

\begin{table*}[t]
\centering
\caption{Exact delivery (\%) for \texttt{Gemini-4-Hydrogen (Low)} and three local baselines. The current file (Live) or planned file (Plan) supplies omitted values. On \ioSample{}, we give median end-to-end latency (ms) for all conditions and \texttt{Pass@2s} for \texttt{SymExec}. Parentheses in Gemini rows give blocked outputs, and Ident.\ denotes identifiable episodes.}
\label{tab:app_frontier}
\fontsize{9}{10.4}\selectfont
\setlength{\tabcolsep}{2pt}
\begin{tabular*}{\textwidth}{@{\extracolsep{\fill}}lrrrrrrrr@{}}
\toprule
\textbf{Model or subset} & \textbf{Live} & \multicolumn{2}{c}{\textbf{Plan}} & \multicolumn{2}{c}{\textbf{Symmetric preview}} & \textbf{Provenance} & \textbf{SymExec} & \textbf{Pass@2s} \\
\cmidrule(lr){3-4}\cmidrule(lr){5-6}
Executor default & Live & Live & Plan & Live & Plan & Plan & Plan &  \\
\midrule
\multicolumn{9}{@{}l}{\textbf{A. \ioSample{} ($48$ episodes on $33$ documents)}} \\
Gemini-4-H & 37.5 (0) & 64.6 (0) & 64.6 (0) & 70.8 (0) & 66.7 (0) & \textbf{100.0} (0) & \textbf{100.0} (0) & 0\% \\
Gemini-4-H, Ident. ($30$) & 60.0 & 100.0 & 100.0 & 100.0 & 100.0 & 100.0 & 100.0 &  \\
Gemini-4-H, ms & 7,388 & 7,577 & 7,423 & 7,419 & 6,913 & 6,946 & 6,964 &  \\
\addlinespace[2pt]
Qwen4-35B & 31.2 & 58.3 & 56.2 & 60.4 & 60.4 & 93.8 & 100.0 & 100\% \\
Qwen4-35B, ms & 825 & 913 & 892 & 967 & 924 & 798 & 773 &  \\
Gemma-4-E4B & 16.7 & 22.9 & 58.3 & 29.2 & 54.2 & 83.3 & 91.7 & 77.1\% \\
Gemma-4-E4B, ms & 920 & 793 & 766 & 744 & 967 & 701 & 795 &  \\
Qwen3.5-4B & 8.3 & 10.4 & 18.8 & 37.5 & 22.9 & 39.6 & 77.1 & 62.5\% \\
Qwen3.5-4B, ms & 1,521 & 1,556 & 1,538 & 1,369 & 1,372 & 1,499 & 1,616 &  \\
\midrule
\multicolumn{9}{@{}l}{\textbf{B. \ioPrefix{} ($24$ episodes on $16$ documents)}} \\
Gemini-4-H & 41.7 (1) & 75.0 (0) & 70.8 (0) & 75.0 (0) & 75.0 (0) & \textbf{100.0} (0) & \textbf{100.0} (0) & --- \\
Gemini-4-H, Ident. ($16$) & 43.8 & 100.0 & 100.0 & 100.0 & 100.0 & 100.0 & 100.0 &  \\
\bottomrule
\end{tabular*}
\end{table*}

\begin{table*}[t]
\centering
\caption{Blocked outputs (out of $192$) and exact delivery (\%) by subset on \ioCore{}. The plan identifies $120$ targets (Ident.) and leaves $72$ ambiguous (Ambig.). Skip marks the $24$ requests that leave the first operation unchanged. In the $16$ Diff cases, the target slots differ from the slots in $\Pi_1$. For omissions only, $n$ counts executable \texttt{Plan (Live-Def)} replies on the $136$ episodes with writes to preserve. Any and All give percentages omitting at least one or all such writes (Appendix~\ref{app:legacy_preview}).}
\label{tab:app_stratified_full}
\fontsize{9}{10.1}\selectfont
\setlength{\tabcolsep}{3.7pt}
\begin{tabular*}{\textwidth}{@{\extracolsep{\fill}}lrrrrrrrrrr@{}}
\toprule
\textbf{Omissions} & \multicolumn{5}{c}{\makebox[0pt]{\textbf{Qwen4-35B} ($n{=}136$)\quad Any $5.1\%$, All $5.1\%$}} & \multicolumn{5}{c}{\makebox[0pt]{\textbf{Qwen3.5-4B} ($n{=}136$)\quad Any $19.1\%$, All $11.8\%$}} \\
\cmidrule(lr){2-6}\cmidrule(lr){7-11}
\textbf{Condition} & \textbf{Blocked} & \textbf{Ident.} & \textbf{Ambig.} & \textbf{Skip} & \textbf{Diff} & \textbf{Blocked} & \textbf{Ident.} & \textbf{Ambig.} & \textbf{Skip} & \textbf{Diff} \\
\midrule
\texttt{Live} & 0 & 45.0 & 9.7 & 95.8 & 93.8 & 0 & 12.5 & 2.8 & 37.5 & 6.2 \\
\texttt{Plan (Live-Def)} & 0 & 92.5 & 11.1 & 100.0 & 100.0 & 0 & 29.2 & 1.4 & 45.8 & 75.0 \\
\texttt{Plan (Plan-Def)} & 0 & 89.2 & 13.9 & 100.0 & 100.0 & 0 & 34.2 & 0.0 & 29.2 & 93.8 \\
\texttt{Prev$_{\mathrm{sym}}$ (Live-Def)} & 0 & 95.8 & 12.5 & 100.0 & 100.0 & 0 & 55.8 & 2.8 & 62.5 & 56.2 \\
\texttt{Prev$_{\mathrm{sym}}$ (Plan-Def)} & 0 & 95.0 & 11.1 & 100.0 & 100.0 & 0 & 47.5 & 5.6 & 45.8 & 81.2 \\
\texttt{Provenance} & 0 & 95.8 & 100.0 & 91.7 & 100.0 & 0 & 65.8 & 15.3 & 50.0 & 93.8 \\
\texttt{SymExec} & 0 & 99.2 & 100.0 & 95.8 & 100.0 & 0 & 83.3 & 68.1 & 37.5 & 100.0 \\
\midrule
\textbf{Omissions} & \multicolumn{5}{c}{\makebox[0pt]{\textbf{Gemma-4-E4B} ($n{=}134$)\quad Any $69.4\%$, All $63.4\%$}} & \multicolumn{5}{c}{\makebox[0pt]{\textbf{Gemma-4-E2B} ($n{=}131$)\quad Any $32.1\%$, All $19.8\%$}} \\
\cmidrule(lr){2-6}\cmidrule(lr){7-11}
\textbf{Condition} & \textbf{Blocked} & \textbf{Ident.} & \textbf{Ambig.} & \textbf{Skip} & \textbf{Diff} & \textbf{Blocked} & \textbf{Ident.} & \textbf{Ambig.} & \textbf{Skip} & \textbf{Diff} \\
\midrule
\texttt{Live} & 2 & 28.3 & 5.6 & 62.5 & 56.2 & 16 & 18.3 & 2.8 & 45.8 & 37.5 \\
\texttt{Plan (Live-Def)} & 2 & 28.3 & 5.6 & 100.0 & 25.0 & 7 & 37.5 & 2.8 & 75.0 & 25.0 \\
\texttt{Plan (Plan-Def)} & 2 & 85.8 & 6.9 & 100.0 & 93.8 & 4 & 61.7 & 5.6 & 79.2 & 75.0 \\
\texttt{Prev$_{\mathrm{sym}}$ (Live-Def)} & 2 & 40.8 & 4.2 & 100.0 & 50.0 & 37 & 51.7 & 2.8 & 79.2 & 12.5 \\
\texttt{Prev$_{\mathrm{sym}}$ (Plan-Def)} & 2 & 87.5 & 4.2 & 100.0 & 87.5 & 24 & 58.3 & 4.2 & 66.7 & 56.2 \\
\texttt{Provenance} & 0 & 95.8 & 47.2 & 100.0 & 100.0 & 20 & 64.2 & 8.3 & 70.8 & 56.2 \\
\texttt{SymExec} & 1 & 93.3 & 91.7 & 83.3 & 100.0 & 9 & 68.3 & 16.7 & 87.5 & 25.0 \\
\bottomrule
\end{tabular*}
\par\vspace{2pt}\parbox{\textwidth}{In \texttt{Qwen4}, \texttt{Qwen3.5}, \texttt{E4B}, \texttt{E2B} order, \texttt{Rollback} blocks $0/0/0/3$ outputs and scores $35.0/20.8/15.8/25.0\%$ on identifiable episodes. The \texttt{No-Prov Gate} blocks $6/36/8/31$ and scores $98.3/60.8/89.2/48.3\%$ on the same subset (Table~\ref{tab:main_v6}).}
\end{table*}

\subsection{Positional Cues and Statistical Tests}
\label{app:pos_kikuta}

\textbf{Position in the plan.} We count writes in $\Pi_1$ that change from $S_1^*$ to $T$. \ioCore{} uses $13$ Turn-1 and $15$ Turn-2 templates with slot IDs. Synthetic labels such as \texttt{Scope} appear in $144/192$ episodes. Six regex patterns match $126/192$ revisions. Revised positions follow $\{[1]: 96,\, [1,2]: 40,\, [2]: 24,\, [1,2,3]: 16,\, [1,3,4]: 8,\, [1,2,3,4]: 8\}$. The first write changes in $168/192$ episodes. Changes form a prefix in $160/192$. Target and planned slots coincide in $176/192$.

In \ioPrefix{} ($16$ documents, eight episodes per regime), positions follow $\{[1]: 10,\, [1,2]: 10,\, [1,2,3]: 4\}$. All $24$ form a prefix. Four also have a target outside $\Pi_1$.

In \ioLater{} ($24$ documents, $12$ episodes per regime), positions follow $\{[2]: 6,\, [3]: 6,\, [2,3]: 13,\, [2,4]: 5,\, [3,4]: 2,\, [2,3,4,5]: 4\}$. None revises the first write. Four episodes also have a target outside $\Pi_1$. The most common tuple covers $36.1\%$ of episodes.

\textbf{Task differences.} On each file, the \ioFreeform{} plans use different slot sets from all \ioCore{} plans. Only \ioLater{} includes filtered aggregates and conflicts (four each). The subsets use disjoint documents, so scores cannot isolate write position. In $55/60$ episodes only the first write has committed.

We edited and approved LLM drafts based on sanitized summaries without hidden targets. All nine checks in \texttt{audit\_naturalistic\_slice60.py} passed. Both $u_1$ and $u_2$ omit slot IDs and synthetic labels. No revision matches the regex. Prompts match within all $10$ \texttt{R1} pairs under \texttt{Live} and all $10$ \texttt{R2} pairs under \texttt{Preview}. All $60$ reference files pass verification.

\textbf{External JSON tasks.} On \textsc{RevPropBench-120}, \texttt{EDGE\_CAP=80} truncates $27/120$ heuristic traces. Strict $S_{\mathrm{live}}$ validation blocks $8$ invalid patches for \texttt{Qwen4-35B-A3B}, $32$ for \texttt{Qwen3.5-4B}, $16$ for \texttt{Gemma-4-E4B}, and $21$ for \texttt{Gemma-4-E2B}. Without hidden $S_1^*$ values, $24$, $4$, $3$, and $2$ deliveries lose credit, respectively. We logged both flags per item in \texttt{per\_episode\_ledger.json} and verified them with \texttt{reconstruct\_from\_ledger.py}.

We apply Holm's correction to all six pairs of the four \textsc{RevPropBench} conditions. In the model order of Table~\ref{tab:ambiguity_external}B, adjusted $p$-values for \texttt{Native} versus the live patch are $0.0006$, $0.0048$, $0.0196$ and $0.1926$. Against the same patch on the plan they are $0.0006$, $0.0249$, $0.0196$ and $0.5341$.

For \texttt{E2B}, \texttt{Two-Stage} vs.\ \texttt{Live} gives $p{=}0.0002\to H_6{=}0.0012$. Step-down monotonicity ties \texttt{Trace} vs.\ \texttt{Live} ($0.0076\to 0.0380$) with \texttt{Two-Stage} vs.\ \texttt{Native} ($0.0079\to 0.0380$). The remaining pairs are \texttt{Two-Stage} vs.\ \texttt{Trace} ($0.0642\to 0.1926$), \texttt{Native} vs.\ \texttt{Live} ($0.0664\to 0.1926$), and \texttt{Trace} vs.\ \texttt{Native} ($0.2328\to 0.2328$).

\textbf{Inference.} We use exact clustered sign-flip tests for online \ioCore{}, \ioFreeform{} and frontier comparisons (Table~\ref{tab:app_full_dp} gives the DP results for Table~\ref{tab:factorial_stats}). Within-model replay, thinking and \textsc{RevPropBench-120} tests use $10{,}000$ clustered sign-flip draws. For $95\%$ cluster-bootstrap intervals we use $2{,}000$ draws for frontier, thinking and within-model replay, and $10{,}000$ for online \ioCore{}, \ioFreeform{}, \textsc{RevPropBench-120} and cross-model Gemma contrasts (Appendix~\ref{app:legacy_preview}).

\textbf{Split text runs.} We reran \texttt{reconstruct\_from\_ledger.py} on $46$ documents ($184$ episodes). We excluded \texttt{ZEN6-EN-21} (split runs in \texttt{S6.T3}) and \texttt{ZEN6-EN-24} (\texttt{S13.T8} and a collaborator's edit to \texttt{S1.T10}).

The main gains persist ($15$ raw $p{<}0.05$). Changing the \texttt{Plan} default adds $+38.0\text{ pp}$ for \texttt{E4B} ($p{=}3.7\times 10^{-9}$) and $+16.8\text{ pp}$ for \texttt{E2B} ($p{=}1.5\times 10^{-5}$). \texttt{Qwen3.5} gains $17.4$ points with the symmetric preview under \texttt{Live-Def} ($p{=}0.0006$) and $29.9$ with \texttt{SymExec} ($p{<}10^{-5}$). \texttt{Qwen4} gains $+32.6\text{ pp}$ with \texttt{+Prov} ($p{=}2.1\times 10^{-6}$). The \texttt{E4B} difference for \texttt{Plan-Live} vs.\ \texttt{Live} shifts from $0$ to $-2/184$.

After exclusion, $12$ of $13$ contrasts remain significant under $H_7$ and $9$ of $12$ under $H_{28}$. Only \texttt{Qwen3.5} on \texttt{Plan-Live vs.\ Live} crosses the $H_7$ threshold ($0.0267\to 0.0581$). The three $H_{28}$ changes affect \texttt{Qwen3.5} on \texttt{Prev-Plan vs.\ Plan-Plan} ($0.0348\to 0.0580$, $H_7{=}0.0153$) and \texttt{+Prov} ($0.0435\to 0.0602$, $H_7{=}0.0153$), and \texttt{E4B} on \texttt{+SymExec} ($0.0435\to 0.1027$, $H_7{=}0.0242$).

On four more decks (\texttt{ZEN6-EN-07}, \texttt{08}, \texttt{14}, \texttt{16}), replacing an XML text run can leave stray text in adjacent runs. Post hoc replay preserves the Gemma reversal and model--default interaction after excluding all six decks ($N{=}168$: \texttt{E4B} $35\to 106$, \texttt{E2B} $47\to 74$, $+26.2\text{ pp}$, $p{=}9.3\times 10^{-6}$) and on the $96$ native Excel episodes alone ($24$ workbooks: \texttt{E4B} $19\to 61$, \texttt{E2B} $32\to 52$, $+22.9\text{ pp}$, $p{=}0.0038$).

\begin{table*}[t]
\centering
\caption{Exact two-sided sign-flip tests for Table~\ref{tab:factorial_stats} ($192$ episodes, $48$ document clusters). We compute raw $p$ by dynamic programming and adjust within each model ($H_7$) or across all $28$ tests ($H_{28}$, $7$ contrasts $\times$ $4$ models). Rows marked $^\circ$ use the exploratory symmetric previews. The seven conditions fixed before inference are listed in Appendix~\ref{app:prompts}.}
\label{tab:app_full_dp}
\fontsize{8}{10.9}\selectfont
\setlength{\tabcolsep}{1.65pt}
\begin{tabular*}{\textwidth}{@{\extracolsep{\fill}}lrrr@{\hskip 9pt}rrr@{\hskip 9pt}rrr@{\hskip 9pt}rrr@{}}
\toprule
\textbf{Comparison} & \multicolumn{3}{c}{\textbf{Qwen4-35B}} & \multicolumn{3}{c}{\textbf{Qwen3.5-4B}} & \multicolumn{3}{c}{\textbf{Gemma-4-E4B}} & \multicolumn{3}{c}{\textbf{Gemma-4-E2B}} \\
\cmidrule(lr){2-4}\cmidrule(lr){5-7}\cmidrule(lr){8-10}\cmidrule(lr){11-13}
 & $p$ & $H_7$ & $H_{28}$ & $p$ & $H_7$ & $H_{28}$ & $p$ & $H_7$ & $H_{28}$ & $p$ & $H_7$ & $H_{28}$ \\
\midrule
Plan (Live) vs. Live & $<10^{-5}$ & $<10^{-5}$ & $\boldsymbol{<10^{-5}}$ & 0.0089 & 0.0267 & 0.1424 & 1.0000 & 1.0000 & 1.0000 & 0.0002 & 0.0011 & \textbf{0.0040} \\
Plan (Plan) vs. Plan (Live) & 0.7266 & 1.0000 & 1.0000 & 0.3945 & 0.4805 & 1.0000 & $<10^{-5}$ & $<10^{-5}$ & $\boldsymbol{<10^{-5}}$ & $<10^{-4}$ & 0.0001 & \textbf{0.0003} \\
Prev (Plan) vs. Prev (Live)$^\circ$ & 0.7812 & 1.0000 & 1.0000 & 0.2402 & 0.4805 & 1.0000 & $<10^{-5}$ & $<10^{-5}$ & $\boldsymbol{<10^{-5}}$ & 0.1782 & 0.7079 & 1.0000 \\
Prev (Live) vs. Plan (Live)$^\circ$ & 0.2734 & 1.0000 & 1.0000 & 0.0004 & 0.0022 & \textbf{0.0073} & 0.0211 & 0.0634 & 0.3172 & 0.0347 & 0.1737 & 0.4864 \\
Prev (Plan) vs. Plan (Plan)$^\circ$ & 0.3916 & 1.0000 & 1.0000 & 0.0018 & 0.0092 & \textbf{0.0348} & 1.0000 & 1.0000 & 1.0000 & 0.5052 & 0.7079 & 1.0000 \\
Provenance vs. Prev (Plan)$^\circ$ & $<10^{-5}$ & $<10^{-5}$ & $\boldsymbol{<10^{-4}}$ & 0.0024 & 0.0097 & \textbf{0.0435} & $<10^{-5}$ & $<10^{-4}$ & \textbf{0.0001} & 0.1770 & 0.7079 & 1.0000 \\
SymExec vs. Provenance & 0.1250 & 0.6250 & 1.0000 & $<10^{-5}$ & $<10^{-5}$ & $\boldsymbol{<10^{-5}}$ & 0.0025 & 0.0102 & \textbf{0.0435} & 0.2018 & 0.7079 & 1.0000 \\
\bottomrule
\end{tabular*}
\par\vspace{2pt}\parbox{\textwidth}{Parentheses give the executor default. Bold marks $H_{28}<0.05$.}
\end{table*}

\begin{table*}[t]
\centering
\caption{\texttt{R4} outcomes ($48$ episodes). On \texttt{Conflict-16}, we count exact deliveries and conflict alerts without exact delivery separately. We measure alert recall on the $16$ conflicts and false alarms on the $176$ other episodes ($160$ with no external edit and $16$ with an off-plan edit). The last columns give exact delivery on \texttt{Live-Formula-16} and \texttt{Multi-Revert-16}.}
\label{tab:app_r4_split}
\fontsize{9}{10.5}\selectfont
\setlength{\tabcolsep}{2pt}
\begin{tabular*}{\textwidth}{@{\extracolsep{\fill}}llrrrrrr@{}}
\toprule
\textbf{Model} & \textbf{Condition} & \textbf{Conflict exact} & \textbf{Alert only} & \textbf{Recall} & \textbf{False alarms} & \textbf{Formula} & \textbf{Multi-revert} \\
\midrule
\multirow{3}{*}{\texttt{Qwen4-35B-A3B}}
& \texttt{Plan (Plan-Def)} & 10/16 & 6 & 16/16 (100\%) & 0/176 (0\%) & 16/16 (100.0\%) & 11/16 (68.8\%) \\
& \texttt{Provenance} & 15/16 & 1 & 16/16 (100\%) & 0/176 (0\%) & 16/16 (100.0\%) & 14/16 (87.5\%) \\
& \texttt{SymExec} & 16/16 & 0 & 16/16 (100\%) & 0/176 (0\%) & 16/16 (100.0\%) & 16/16 (100.0\%) \\
\midrule
\multirow{3}{*}{\texttt{Qwen3.5-4B}}
& \texttt{Plan (Plan-Def)} & 0/16 & 0 & 0/16 (0\%) & 0/176 (0\%) & 15/16 (93.8\%) & 9/16 (56.2\%) \\
& \texttt{Provenance} & 1/16 & 0 & 1/16 (6\%) & 0/176 (0\%) & 15/16 (93.8\%) & 15/16 (93.8\%) \\
& \texttt{SymExec} & 15/16 & 1 & 16/16 (100\%) & 0/176 (0\%) & 16/16 (100.0\%) & 16/16 (100.0\%) \\
\midrule
\multirow{3}{*}{\texttt{Gemma-4-E4B}}
& \texttt{Plan (Plan-Def)} & 10/16 & 6 & 16/16 (100\%) & 0/176 (0\%) & 15/16 (93.8\%) & 8/16 (50.0\%) \\
& \texttt{Provenance} & 16/16 & 0 & 16/16 (100\%) & 0/176 (0\%) & 16/16 (100.0\%) & 13/16 (81.2\%) \\
& \texttt{SymExec} & 16/16 & 0 & 16/16 (100\%) & 0/176 (0\%) & 16/16 (100.0\%) & 12/16 (75.0\%) \\
\midrule
\multirow{3}{*}{\texttt{Gemma-4-E2B}}
& \texttt{Plan (Plan-Def)} & 6/16 & 10 & 16/16 (100\%) & 0/176 (0\%) & 12/16 (75.0\%) & 1/16 (6.2\%) \\
& \texttt{Provenance} & 6/16 & 6 & 12/16 (75\%) & 0/176 (0\%) & 9/16 (56.2\%) & 6/16 (37.5\%) \\
& \texttt{SymExec} & 11/16 & 3 & 14/16 (88\%) & 0/176 (0\%) & 4/16 (25.0\%) & 3/16 (18.8\%) \\
\bottomrule
\end{tabular*}
\end{table*}

\subsection{Prompt Examples and Patch Execution}
\label{app:prompt_examples}

\paragraph{A hidden rule (\texttt{SSB6-493-5}, \texttt{R2} \texttt{conditional\_tier}).}
The \texttt{Plan (Plan-Def)} system prompt reads in part, \emph{``You are revising a document using $S_0$, $S_{\mathrm{live}}$, and $\Pi_1$, without a materialized preview of $S_1^*$. Unmentioned slots automatically retain $S_1^*$. Output a single JSON object \texttt{\{"updates":\allowbreak\{"<slot\_id>":\allowbreak"<complete\_final\_value>"\},\allowbreak"revert":\allowbreak["<slot\_id>"]\}}.''}

The user prompt lists visible $S_0$ and $S_{\mathrm{live}}$ slots, $\Pi_1$ in JSON (done, inflight or queued), collaborator attachments, $u_1$ and $u_2$. For \texttt{Provenance} and \texttt{SymExec}, \texttt{G\_1.summarize\_for\_prompt()} prepends the rule linking \texttt{A2} to \texttt{A1}.

\noindent\begin{minipage}{\linewidth}
\fontsize{7.5}{9.4}\selectfont\ttfamily\raggedright
param x = 62 (int) -> slot 'Imported Data'!A2\\
conditional\_tier tier\_out(x: [>= 80 -> 'Tier: Priority-A';\\
\hspace*{1em}>= 50 -> 'Tier: Standard-B']; default='Tier: Watch-C')\\
\hspace*{1em}-> Tier: Standard-B -> slot 'Imported Data'!A1
\end{minipage}

\noindent\begin{minipage}{\linewidth}
\textbf{The four operations in \texttt{SymExec}.}
The model returns one JSON line, shown here with line breaks.
\par\smallskip
{\small\ttfamily\raggedright
\{"modify\_params": \{node\_id: val\},\\
\phantom{\{}"pin\_nodes": [node\_or\_slot],\\
\phantom{\{}"revert\_nodes": [node\_or\_slot],\\
\phantom{\{}"patch\_slots": \{slot\_id: val\}\}\par}
\smallskip
The executor updates parameters and recomputes downstream nodes in topological order on $G_1$. It keeps pinned slots at $S_1^*$, restores reverted slots to $S_0$, then applies literal patches before fenced settlement.
\end{minipage}

Before masking, \ioCore{} and \ioFreeform{} use only \texttt{affine}, \texttt{conditional\_tier}, \texttt{filter\_aggregate} and \texttt{template\_render}. The engine also supports \texttt{conservation\_split}, \texttt{calendar\_project} and \texttt{opaque\_step}.

\begin{figure*}[t]
    \centering
    \includegraphics[width=\textwidth]{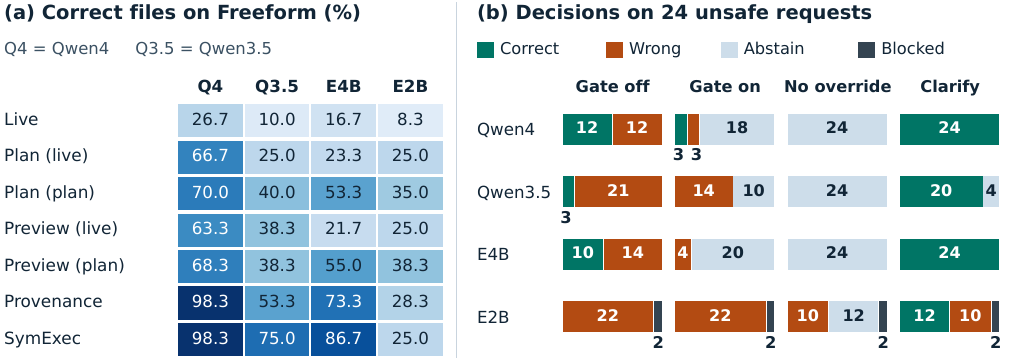}
    \vspace{-4pt}
    \caption{\textbf{(a)} Exact delivery on \ioFreeform{} ($40$ documents, no template matches). Parentheses indicate the default. Table~\ref{tab:app_nat60} gives intervals. \textbf{(b)} We apply four policies to the same $24$ saved \texttt{R3-Unsafe} responses per model. Gate off uses the shift rule. Clarify adds one oracle choice to No-Override. The parser blocks two \texttt{E2B} answers under every policy.}
    \label{fig:nat24_amb}
\end{figure*}

\paragraph{Applying patches on \textsc{RevPropBench-120}.}
For \texttt{live\_partial\_simulated}, we replay the Turn-1 JSON conversation and freeze $S_{\mathrm{live}}$ after $n_{\mathrm{committed}} = \max(1, \lfloor n_{\mathrm{total}}/2 \rfloor)$ assistant turns. The model sees $(S_{\mathrm{live}}, \{u_1^{(t)}\}, u_2)$. We withhold subsequent turns and $S_1^*$.

Under RFC 6902 we check \texttt{replace} and \texttt{remove} targets and each \texttt{add} parent in $S_{\mathrm{live}}$. A missing required key or invalid index sets \texttt{live\_apply\_ok=False} and \texttt{exact\_match=False}. Hidden values in $S_1^*$ cannot repair the patch.

We test both starting states with \texttt{APPLY\_PATCH(state, patch) == expected\_json}. On $S_1^*$, \texttt{Qwen4}, \texttt{Qwen3.5}, \texttt{E4B} and \texttt{E2B} match the official \texttt{SCORE\_STRICT} counts ($25$, $4$, $3$, $2$ of $120$); on $S_{\mathrm{live}}$ the same patches score $1$, $0$, $0$, $0$.

Both \texttt{inferred\_trace\_direct} and \texttt{two\_stage\_patch} infer dependencies from the Turn-1 conversation and $S_1^*$ alone. Six deterministic rules supply edges (\texttt{name\_or\_formula\_ref}, \texttt{shared\_value\_ref}, \texttt{numeric\_product}, \texttt{numeric\_sum}, \texttt{array\_sum}, \texttt{array\_count}). The $80$-edge cap truncates $27/120$ traces.

\begin{table*}[t]
\centering
\caption{Exploratory evaluation on \ioFreeform{}. Panel A is a subset of Panel B. We report exact delivery (\%) with $95\%$ confidence intervals for the seven conditions below. The seven comparisons follow the rows of Table~\ref{tab:app_full_dp}. Symbols give Holm-adjusted thresholds for clustered exact tests ($^\dagger H_7{<}0.05$, $^* H_{28}{<}0.05$, $^{**} H_{28}{<}0.01$). Bold marks the highest accuracy in each column of each panel.}
\label{tab:app_nat60}
\fontsize{9}{11.2}\selectfont
\setlength{\tabcolsep}{2.5pt}
\begin{tabular*}{\textwidth}{@{\extracolsep{\fill}}lcccc@{}}
\toprule
\textbf{Condition} & \textbf{Qwen4-35B} & \textbf{Qwen3.5-4B} & \textbf{Gemma-4-E4B} & \textbf{Gemma-4-E2B} \\
\midrule
\multicolumn{5}{@{}l}{\textbf{A. \ioLater{} ($36$ episodes, $24$ disjoint documents, $0\%$ prefixes)}} \\
\texttt{Live} & \mbox{27.8 [13.5,46.9]} & \mbox{11.1 [2.5,23.5]} & \mbox{16.7 [5.1,31.2]} & \mbox{8.3 [0.0,20.0]} \\
\texttt{Plan (Live-Def)} & \mbox{63.9 [44.2,83.9]} & \mbox{33.3 [16.2,53.3]} & \mbox{22.2 [10.0,37.5]} & \mbox{36.1 [18.4,57.1]} \\
\texttt{Plan (Plan-Def)} & \mbox{66.7 [45.9,87.9]} & \mbox{47.2 [27.8,68.4]} & \mbox{47.2 [26.5,68.6]} & \mbox{41.7 [22.9,62.9]} \\
\texttt{Prev$_{\mathrm{sym}}$ (Live-Def)} & \mbox{61.1 [41.9,81.2]} & \mbox{41.7 [23.1,62.9]} & \mbox{11.1 [2.5,24.1]} & \mbox{30.6 [15.0,50.0]} \\
\texttt{Prev$_{\mathrm{sym}}$ (Plan-Def)} & \mbox{66.7 [45.9,87.9]} & \mbox{36.1 [17.9,57.1]} & \mbox{52.8$^\dagger$ [32.4,73.5]} & \mbox{\textbf{47.2} [27.8,67.6]} \\
\texttt{Provenance} & \mbox{97.2 [91.4,100]} & \mbox{50.0 [30.8,71.1]} & \mbox{72.2 [53.1,89.2]} & \mbox{38.9 [19.4,60.0]} \\
\texttt{SymExec} & \mbox{\textbf{100.0} [100,100]} & \mbox{\textbf{77.8} [59.0,94.3]} & \mbox{\textbf{86.1} [71.9,97.3]} & \mbox{33.3 [15.4,54.3]} \\
\midrule
\multicolumn{5}{@{}l}{\textbf{B. \ioFreeform{} ($60$ episodes, $40$ documents, $0/60$ template matches)}} \\
\texttt{Live} & \mbox{26.7 [15.6,40.0]} & \mbox{10.0 [3.2,19.0]} & \mbox{16.7 [7.7,27.8]} & \mbox{8.3 [1.7,16.1]} \\
\texttt{Plan (Live-Def)} & \mbox{66.7$^{**}$ [51.6,81.7]} & \mbox{25.0 [13.3,38.9]} & \mbox{23.3 [13.3,35.1]} & \mbox{25.0 [13.1,38.6]} \\
\texttt{Plan (Plan-Def)} & \mbox{70.0 [54.8,85.0]} & \mbox{40.0 [26.2,55.6]} & \mbox{53.3$^\dagger$ [37.5,69.0]} & \mbox{35.0 [20.7,50.0]} \\
\texttt{Prev$_{\mathrm{sym}}$ (Live-Def)} & \mbox{63.3 [48.4,78.6]} & \mbox{38.3 [24.6,54.4]} & \mbox{21.7 [11.8,33.3]} & \mbox{25.0 [13.3,38.3]} \\
\texttt{Prev$_{\mathrm{sym}}$ (Plan-Def)} & \mbox{68.3 [53.2,83.3]} & \mbox{38.3 [24.6,54.1]} & \mbox{55.0$^{*}$ [39.3,70.7]} & \mbox{\textbf{38.3} [23.7,53.6]} \\
\texttt{Provenance} & \mbox{\textbf{98.3}$^{*}$ [94.7,100]} & \mbox{53.3 [39.1,67.9]} & \mbox{73.3 [59.6,86.0]} & \mbox{28.3 [15.0,43.4]} \\
\texttt{SymExec} & \mbox{\textbf{98.3} [94.5,100]} & \mbox{\textbf{75.0} [60.3,88.3]} & \mbox{\textbf{86.7} [76.3,95.2]} & \mbox{25.0 [12.7,39.3]} \\
\bottomrule
\end{tabular*}
\vspace{2pt}
\parbox{\textwidth}{\fontsize{8}{9.3}\selectfont \emph{Selected differences.} \ioLater{} \texttt{E4B} \texttt{Prev} Default $+41.7\text{ pp}$ ($p{=}0.0059$, $H_7{=}0.0410^\dagger$). \ioFreeform{} \texttt{E4B} \texttt{Plan} Default $+30.0\text{ pp}$ ($p{=}0.0024$, $H_7{=}0.0146^\dagger$), \texttt{Prev} Default $+33.3\text{ pp}$ ($p{=}0.0014$, $H_7{=}0.0096$, $H_{28}{=}0.0357^*$). \texttt{Qwen4} \texttt{Plan-Live vs Live} $+40.0\text{ pp}$ ($H_{28}{=}0.0017^{**}$), \texttt{+Prov} $+30.0\text{ pp}$ ($H_{28}{=}0.0264^*$). \texttt{Qwen3.5} \texttt{+SymExec} $+21.7\text{ pp}$ ($p{=}0.0220$).}
\end{table*}

\subsection{Thinking Budget for \texttt{Qwen3.5-4B}}
\label{app:thinking_ablation}

Unconstrained thinking exceeds $2{,}048$ tokens at a median latency of about $23.5$ seconds. On \ioSample{} we allow $512$ thinking and $512$ JSON tokens. Four conditions take $192$ trials ($382$ HTTP requests). Adding $48$ \texttt{Plan (Live-Def)} trials gives $240$, with no transport errors or verifier exceptions.

All $34$ replies requiring preservation decode successfully. Of these, $16$ omit a required write and $15$ omit all. Changing the default fixes $12/16$. With thinking on, \texttt{SymExec} gains $41.7$ points over the symmetric preview ($p{=}0.0053$, $H_4{=}0.0212$, Table~\ref{tab:app_thinking}). It solves every \texttt{R2} case at $4.6$ times the latency of \texttt{SymExec} without thinking.

\begin{table*}[t]
\centering
\caption{\texttt{Qwen3.5-4B} on the same \ioSample{} episodes ($N{=}48$, $33$ documents) with \texttt{thinking=off} and \texttt{thinking=on} ($512$-token budget). We used BF16, \texttt{vLLM 0.34.0}, and concurrency $4$. The $240$ \texttt{thinking=on} trials had $0$ transport errors and $1$ blocked parse in \texttt{Provenance}.}
\label{tab:app_thinking}
\fontsize{9}{10.8}\selectfont
\setlength{\tabcolsep}{2.1pt}
\begin{tabular*}{\textwidth}{@{\extracolsep{\fill}}lrrrrrrrrrr@{}}
\toprule
& \multicolumn{4}{c}{\textbf{Thinking off}} & \multicolumn{6}{c}{\textbf{Thinking on (512 tokens)}} \\
\cmidrule(lr){2-5}\cmidrule(lr){6-11}
\textbf{Condition} & \textbf{Exact} & \textbf{Med. ms} & \textbf{Pass@2s} & \textbf{Tokens} & \textbf{Exact} & \textbf{Id30} & \textbf{R2} & \textbf{Med. ms} & \textbf{Pass@2s} & \textbf{Tokens} \\
\midrule
\texttt{Plan (Live-Def)} & 10.4\% & 1,556 & 8.3\% & 53 & 25.0\% & 40.0\% & 0.0\% & 8,625 & 0.0\% & 564 \\
\texttt{Plan (Plan-Def)} & 18.8\% & 1,538 & 16.7\% & 53 & 41.7\% & 60.0\% & 8.3\% & 7,766 & 0.0\% & 568 \\
\texttt{Prev$_{\mathrm{sym}}$ (Plan-Def)} & 22.9\% & 1,372 & 18.8\% & 56 & 45.8\% & 70.0\% & 8.3\% & 7,787 & 0.0\% & 567 \\
\texttt{Provenance} & 39.6\% & 1,499 & 31.2\% & 55 & 68.8\% & 73.3\% & 66.7\% & 7,725 & 0.0\% & 562 \\
\texttt{SymExec} & \textbf{77.1\%} & 1,616 & \textbf{62.5\%} & 64 & \textbf{87.5\%} & 80.0\% & \textbf{100.0\%} & 7,392 & 0.0\% & 543 \\
\bottomrule
\end{tabular*}
\vspace{2pt}
\parbox{\textwidth}{\fontsize{8}{9.3}\selectfont \emph{Permutation tests with \texttt{thinking=on}, clustered by 33 documents ($m{=}4$ Holm).} \texttt{Prev$_{\mathrm{sym}}$} vs.\ \texttt{Plan} $+4.2\text{ pp}$ ($p{=}0.7686$, $H_4{=}0.7686$). \texttt{Provenance} vs.\ \texttt{Prev$_{\mathrm{sym}}$} $+22.9\text{ pp}$ ($p{=}0.0591$, $H_4{=}0.1773$). \texttt{SymExec} vs.\ \texttt{Provenance} $+18.8\text{ pp}$ ($p{=}0.0817$, $H_4{=}0.1773$). \texttt{SymExec} vs.\ \texttt{Prev$_{\mathrm{sym}}$} $+41.7\text{ pp}$ ($p{=}0.0053$, $H_4{=}0.0212$). Replaying saved \texttt{Plan (Live-Def)} outputs under \texttt{Plan-Def} without new calls raises exact delivery $25.0\%\to 50.0\%$ ($+25.0\text{ pp}$, $p_{\mathrm{perm}}{=}0.0042$, $0$ regressions). The online gain is $+16.7\text{ pp}$, exact DP $p{=}0.172$.}
\end{table*}

\subsection{Comparing Previews With and Without the Graph}
\label{app:perslot}

The symmetric preview lists live values separately. The per-slot preview (\texttt{preview\_planned\_perslot}) shows original and planned values together. Applying completed writes in $\Pi_1$ to $S_0$ recovers $S_{\mathrm{live}}$ on all $192$ episodes.

\noindent\begin{minipage}{\linewidth}
The per-slot preview matches the \texttt{Prev$_{\mathrm{sym}}$ (Plan-Def)} system prompt and the \texttt{Provenance} user-message suffix byte for byte. All $768$ local and $48$ cloud calls completed without transport or verifier errors. Changing the layout gives no significant gain (Table~\ref{tab:app_perslot}). With layout fixed, the graph and instructions help three open models ($H_4{<}0.05$) and Gemini ($+33.3$ points, $p{=}0.0039$).
\end{minipage}

\begin{table*}[t]
\centering
\caption{Preview format and graph access with \texttt{Plan-Def}. The symmetric preview lists current values separately. The per-slot preview and \texttt{Provenance} group original and planned values by slot. Open models use \ioCore{} ($192$ episodes, $48$ documents) and Gemini uses \ioSample{} ($48$ episodes, $33$ documents). Panel B gives percentage-point differences, exact $p$ and Holm corrections across the $4$ open models ($H_4$).}
\label{tab:app_perslot}
\fontsize{9}{10.4}\selectfont
\setlength{\tabcolsep}{2pt}
\begin{tabular*}{\textwidth}{@{\extracolsep{\fill}}lrrrrrr@{}}
\toprule
\textbf{A. Exact delivery} & \textbf{Symmetric} & \textbf{Per-slot} & \textbf{Provenance} & \multicolumn{3}{c}{\textbf{Per-slot breakdown}} \\
\cmidrule(lr){5-7}
\textbf{Model} & \textbf{Exact (count)} & \textbf{Exact} & \textbf{Exact (count)} & \textbf{Blocked} & \textbf{Ident.} & \textbf{Ambig.} \\
\midrule
\texttt{Qwen4-35B} & 63.5\% (122) & 63.0\% & 97.4\% (187) & 0 & 90.8\% & 16.7\% \\
\texttt{Qwen3.5-4B} & 31.8\% (61) & 38.0\% & 46.9\% (90) & 0 & 55.8\% & 8.3\% \\
\texttt{Gemma-4-E4B} & 56.2\% (108) & 56.8\% & 77.6\% (149) & 0 & 87.5\% & 5.6\% \\
\texttt{Gemma-4-E2B} & 38.0\% (73) & 40.6\% & 43.2\% (83) & 6 & 62.5\% & 4.2\% \\
\texttt{Gemini-4-H} & 66.7\% (32/48) & 66.7\% & 100.0\% (48/48) & 0 & 100\% & 11.1\% \\
\bottomrule
\end{tabular*}
\par\vspace{5pt}
\begin{tabular*}{\textwidth}{@{\extracolsep{\fill}}lrrrrrrrr@{}}
\toprule
\textbf{B. Differences} & \multicolumn{3}{c}{\textbf{Per-slot minus symmetric}} & \multicolumn{3}{c}{\textbf{Graph + instructions}} & \multicolumn{2}{c}{\textbf{Graph gain on ambiguous cases}} \\
\cmidrule(lr){2-4}\cmidrule(lr){5-7}\cmidrule(lr){8-9}
\textbf{Model} & \textbf{Change} & \textbf{$p$} & \textbf{$H_4$} & \textbf{Change} & \textbf{$p$} & \textbf{$H_4$} & \textbf{Change} & \textbf{$p$} \\
\midrule
\texttt{Qwen4-35B} & $-0.5\text{ pp}$ & 1.00 & 1.00 & \textbf{+34.4 pp} & $1.0{\times}10^{-7}$ & $4.0{\times}10^{-7}$ & \textbf{+83.3 pp} & $1.2{\times}10^{-7}$ \\
\texttt{Qwen3.5-4B} & $+6.2\text{ pp}$ & 0.136 & 0.543 & \textbf{+8.9 pp} & 0.0249 & 0.0497 & $+6.9\text{ pp}$ & 0.0625 \\
\texttt{Gemma-4-E4B} & $+0.5\text{ pp}$ & 1.00 & 1.00 & \textbf{+20.8 pp} & $7.6{\times}10^{-6}$ & $2.3{\times}10^{-5}$ & \textbf{+41.7 pp} & $3.1{\times}10^{-5}$ \\
\texttt{Gemma-4-E2B} & $+2.6\text{ pp}$ & 0.503 & 1.00 & $+2.6\text{ pp}$ & 0.589 & 0.589 & $+4.2\text{ pp}$ & 0.5625 \\
\texttt{Gemini-4-H} & $+0.0\text{ pp}$ & 1.00 & -- & \textbf{+33.3 pp} & 0.0039 & -- & \textbf{+88.9 pp} & --- \\
\bottomrule
\end{tabular*}
\par\vspace{2pt}\parbox{\textwidth}{Graph gains compare \texttt{Provenance} with the per-slot preview. Gemini gains $16/18$ on ambiguous cases. Dashes indicate unreported values.}
\end{table*}

\subsection{Additional Models, Masking, and Wording}
\label{app:crossfamily_opaque}

The $2{,}592$ extra trials in \texttt{per\_episode\_ledger.json} include $2{,}304$ calls across four conditions on three BF16 models, $48$ more with thinking (Appendix~\ref{app:thinking_ablation}) and the two tests below.

Among executable replies with omissions, replay fixes $28/70$ files for \texttt{GLM}, $17/30$ for \texttt{Qwen3} and $2/2$ for \texttt{Llama} (Table~\ref{tab:app_crossfamily_opaque}A). They omit all required pending writes in $34$, $30$ and $1$ replies, respectively.

\begin{samepage}
\textbf{Masking.} We sort by regime and episode ID, then mask every second derived node in topological order within each regime, switching parity for odd regimes. This replaces $14$ affine, $9$ template, $6$ aggregate and one tier operation with \texttt{opaque\_step} across $26/48$ episodes without changing $S_1^*$ ($192$ calls).

\textbf{Wording.} We replace the shared phrase with $24$ distinct status messages ($48$ calls). None retains the cue. All $24$ reference files pass verification.\par
\end{samepage}

\begin{table*}[t]
\centering
\caption{Exploratory checks. Panel A uses $192$ episodes on $48$ documents ($H_3$ adjusts across three models). Of $136$ replies with writes to preserve, we exclude $22$, $2$ and $9$ blocks in row order from the omission rates only. Panel B masks $30/60$ derived nodes with \texttt{opaque\_step} across $26$ episodes of \ioSample{}. Panel C varies the wording of $24$ \texttt{R3-Safe} requests ($0/24$ retain the fixed phrase). In B and C, counts give exact deliveries, wrong commitments and abstentions in that order.}
\label{tab:app_crossfamily_opaque}
\fontsize{9}{10.1}\selectfont
\setlength{\tabcolsep}{1.8pt}
\begin{tabular*}{\textwidth}{@{\extracolsep{\fill}}lrrrrrrr@{}}
\toprule
\multicolumn{8}{@{}l}{\textbf{A. Additional models on \ioCore{} ($0$ transport errors)}} \\
 & \multicolumn{2}{c}{\textbf{Plan, online (blocked)}} & \multicolumn{3}{c}{\textbf{Plan-Def minus Live-Def}} & \multicolumn{2}{c}{\textbf{Any omission (Live-Def)}} \\
\cmidrule(lr){2-3}\cmidrule(lr){4-6}\cmidrule(lr){7-8}
\textbf{Model (family)} & \textbf{Live-Def} & \textbf{Plan-Def} & \textbf{Change} & \textbf{$p$} & \textbf{$H_3$} & \textbf{Rate} & \textbf{Count} \\
\midrule
\texttt{GLM-4-9B} (Zhipu) & 7.8\% (33) & 17.7\% (69) & \textbf{+9.9 pp} & .0004 & .0012 & 61.4\% & 70/114 \\
\texttt{Qwen3-4B} (Alibaba) & 12.0\% (2) & 21.9\% (2) & \textbf{+9.9 pp} & .0005 & .0012 & 22.4\% & 30/134 \\
\texttt{Llama-3.2-3B} (Meta) & 17.7\% (11) & 20.3\% (6) & $+2.6\text{ pp}$ & .395 & .395 & 1.6\% & 2/127 \\
\midrule
& \multicolumn{3}{c}{\textbf{Replay of the same edits}} & \multicolumn{4}{c}{\textbf{Add graph and instructions}} \\
\cmidrule(lr){2-4}\cmidrule(lr){5-8}
\textbf{Model} & \textbf{Live $\to$ Plan} & \textbf{Change} & $p_{\mathrm{perm}}$ & \textbf{Per-slot} & \textbf{Provenance} & \textbf{Change} & $p$ \\
\midrule
\texttt{GLM-4-9B} & 7.8$\to$22.4\% & \textbf{+14.6 pp} & .0001 & 27.6\% & 29.7\% & $+2.1$ pp & .39 \\
\texttt{Qwen3-4B} & 12.0$\to$20.8\% & \textbf{+8.9 pp} & .0001 & 20.3\% & 19.8\% & $-0.5$ pp & 1.0 \\
\texttt{Llama-3.2-3B} & 17.7$\to$18.8\% & $+1.0$ pp & .503 & 24.0\% & 21.9\% & $-2.1$ pp & .63 \\
\bottomrule
\end{tabular*}
\par\vspace{4pt}
\begin{tabular*}{\textwidth}{@{\extracolsep{\fill}}lcccccc@{}}
\toprule
\multicolumn{7}{@{}l}{\textbf{B. Masking $G_1$ on \ioSample{} (counts out of $48$)}} \\
 & \multicolumn{2}{c}{\textbf{Full graph}} & \multicolumn{2}{c}{\textbf{50\% masked}} & \textbf{No graph} & \textbf{50\% masked} \\
\cmidrule(lr){2-3}\cmidrule(lr){4-5}
\textbf{Model} & \textbf{SymExec} & \textbf{Direct} & \textbf{SymExec} & \textbf{Direct} & \textbf{Per-slot} & \textbf{Direct $-$ SymExec} \\
\midrule
\texttt{Qwen4-35B} & \textbf{100.0\%} (48/0/0) & 93.8\% (45/3/0) & 54.2\% (\textbf{26/0/22}) & \textbf{77.1\%} (37/11/0) & 58.3\% (28/20/0) & \textbf{+22.9 pp} ($p{=}.0020$) \\
\texttt{Gemma-4-E4B} & \textbf{91.7\%} (44/4/0) & 83.3\% (40/8/0) & 60.4\% (\textbf{29/3/16}) & \textbf{68.8\%} (33/15/0) & 58.3\% (28/20/0) & $+8.3\text{ pp}$ ($p{=}.3125$, n.s.) \\
\bottomrule
\end{tabular*}
\par\vspace{4pt}
\begin{tabular*}{\textwidth}{@{\extracolsep{\fill}}lccc@{}}
\toprule
\multicolumn{4}{@{}l}{\textbf{C. \texttt{No-Override} on \texttt{R3-Safe} (counts out of $24$, with exact and wrong rates)}} \\
\textbf{Model} & \textbf{Original phrase} & \textbf{New wording} & \textbf{Correct before $\to$ after} \\
\midrule
\texttt{Qwen4-35B} & 22/0/2 (91.7\% ex, 0\% wr) & \textbf{23/0/1 (95.8\% ex, 0\% wr)} & $22\to 23/24$, no wrong deliveries \\
\texttt{Gemma-4-E4B} & 15/7/2 (62.5\% ex, 29.2\% wr) & 11/11/2 (45.8\% ex, 45.8\% wr) & Unchanged $x$ ($10\to 3/12$), pin ($5\to 8/12$) \\
\bottomrule
\end{tabular*}
\end{table*}

%% file: sections/appendix_b_checks.tex
\clearpage
\onecolumn
\subsection{Fixed Answers and Fresh Answers on the Same Tasks}
\label{app:matched_outputs}

Figure~\ref{fig:factorial_2x2}b reuses each \texttt{Plan (Live-Def)} response. In Table~\ref{tab:main_v6} the model answers again after we announce the new default. For \texttt{E4B}, fresh answers fix three wrong deliveries but lose four previously correct files. Two now fail with a wrong delivery. In the other two, the system flags a conflict but misses a target outside it.

\begin{table}[ht!]
\centering
\caption{\textbf{Post hoc comparison on $192$ episodes.} Columns A--C count correct files. The last two columns compare fresh answers with replay under the same default, counting newly correct files and previously correct files lost.}
\label{tab:matched_outputs}
\small
\renewcommand{\arraystretch}{1.14}
\begin{tabular*}{\textwidth}{@{\extracolsep{\fill}}lccccc@{}}
\toprule
 & \multicolumn{2}{c}{\textbf{Same answers}} & \textbf{Fresh answers} & \multicolumn{2}{c}{\textbf{B to C}} \\
\cmidrule(lr){2-3}\cmidrule(lr){4-4}\cmidrule(l){5-6}
\textbf{Model} & A. Live-Def & B. Plan-Def & C. Plan-Def & Gained & Lost \\
\midrule
Qwen4-35B   & 119 & 121 & 117 & 2 & 6 \\
Qwen3.5-4B  & 36 & 46 & 41 & 6 & 11 \\
Gemma-4-E4B & 38 & 109 & 108 & 3 & 4 \\
Gemma-4-E2B & 47 & 74 & 78 & 5 & 1 \\
\bottomrule
\end{tabular*}
\end{table}

\subsection{When a Pending Edit Has Been Canceled}
\label{app:cancel_example}

Consider \texttt{xlsx\_SSB6-247-24\_ep04\_formula}. The user changes \texttt{G2} to $135$, cancels the pending edit to \texttt{A1}, and keeps the planned edit to \texttt{B1}. The current file still has \texttt{Company} in \texttt{A1} and \texttt{Location} in \texttt{B1}. The planned file has \texttt{Pending verification} and \texttt{Reviewed schedule}. The correct file needs one value from each.

\begin{table}[ht!]
\centering
\caption{\textbf{The preferred default depends on which cell the patch omits.} We construct four patches and run each twice through the native workbook verifier. Each sets \texttt{G2} to $135$ and preserves the formula \texttt{=G2*H2} in \texttt{I2}. These eight checks are illustrative and do not enter model scores.}
\label{tab:cancel_example}
\small
\renewcommand{\arraystretch}{1.14}
\begin{tabular*}{\textwidth}{@{\extracolsep{\fill}}llcc@{}}
\toprule
\textbf{Operation on A1} & \textbf{Operation on B1} & \textbf{Live-Def} & \textbf{Plan-Def} \\
\midrule
Omit & Write \texttt{Reviewed schedule} & \textbf{Correct} & Wrong A1 \\
Revert to \texttt{Company} & Omit & Wrong B1 & \textbf{Correct} \\
Revert to \texttt{Company} & Write \texttt{Reviewed schedule} & Correct & Correct \\
Omit & Omit & Wrong B1 & Wrong A1 \\
\bottomrule
\end{tabular*}
\end{table}

On the $32$ formula and multi-revert tasks ($232$ saved responses), the plan retains all $69$ correct files and fixes $65$ more. The first row shows why this need not hold for every patch.

\subsection{Can the System Deliver Both Files in a Pair?}
\label{app:both_files}

In Figure~\ref{fig:overview}a, both scores rise to $85$. Only the case with a cutoff of $80$ changes tier. We verify identical per-slot preview prompts and distinct targets in all $24$ \texttt{R2} and $12$ \texttt{R3-Unsafe} pairs. A randomized policy can solve both sides by chance. Proposition~\ref{prop:info_loss} bounds expected accuracy per episode.

\begin{table}[ht!]
\centering
\caption{\textbf{Correct files per pair, counted post hoc.} Each group partitions the same $36$ pairs by how many files pass verification. The two graph conditions differ in instructions, output format and execution.}
\label{tab:both_files}
\small
\renewcommand{\arraystretch}{1.14}
\begin{tabular*}{\textwidth}{@{\extracolsep{\fill}}lrrrrrrrrr@{}}
\toprule
 & \multicolumn{3}{c}{\textbf{Per-slot preview}} & \multicolumn{3}{c}{\textbf{Graph, direct edits}} & \multicolumn{3}{c}{\textbf{Graph, SymExec}} \\
\cmidrule(lr){2-4}\cmidrule(lr){5-7}\cmidrule(l){8-10}
\textbf{Model} & Neither & One & Both & Neither & One & Both & Neither & One & Both \\
\midrule
Qwen4-35B & 24 & 12 & 0 & 0 & 0 & \textbf{36} & 0 & 0 & \textbf{36} \\
Qwen3.5-4B & 30 & 6 & 0 & 28 & 5 & \textbf{3} & 10 & 3 & \textbf{23} \\
Gemma-4-E4B & 32 & 4 & 0 & 12 & 14 & \textbf{10} & 2 & 2 & \textbf{32} \\
Gemma-4-E2B & 33 & 3 & 0 & 32 & 2 & \textbf{2} & 27 & 6 & \textbf{3} \\
\bottomrule
\end{tabular*}
\end{table}

%% file: sections/appendix_c_datasheet.tex
\clearpage
\section{Datasheet Summary and Licensing}
\label{app:datasheet}

Table~\ref{tab:app_datasheet} summarizes \texttt{DATASHEET.md} (planned for public release), following~\citet{gebru2021datasheets}.

\begin{table}[ht!]
\centering
\caption{Datasheet for \ioBench{} (\ioCore{} and \ioFreeform{}).}
\label{tab:app_datasheet}
\footnotesize
\renewcommand{\arraystretch}{1.07}
\begin{tabular}{@{}>{\raggedright\arraybackslash}p{0.21\textwidth}>{\raggedright\arraybackslash}p{0.75\textwidth}@{}}
\toprule
\textbf{Datasheet Field} & \textbf{Specification} \\
\midrule
\textbf{Purpose \& creators} & We separate what a model sees during revision (\texttt{R1}--\texttt{R3}) from what its executor preserves without another model call. We also test symbolic graph replay and selective abstention. The planned public release excludes private user data. \\
\textbf{Composition} & \ioCore{} contains $192$ English episodes on $48$ OOXML files held out from development, with $4$ episodes per file and $48$ per regime (\texttt{R1}--\texttt{R4}). We use $24$ \texttt{PPTX} decks ($96$ episodes) and $24$ \texttt{XLSX} workbooks ($96$ episodes, $3{,}457$ live \texttt{<f>} formulas). In $16$ episodes on $14$ workbooks, agents must preserve formulas while reverting other cells. \newline
Each episode has $6$--$8$ distractors. In $60$ pairs, the specified view is byte-identical but the correct files differ. The plan identifies the target in $120$ episodes and leaves $72$ ambiguous. Of the $136$ episodes requiring the agent to preserve pending Turn-1 writes, $88$ involve only in-flight writes and $48$ include queued writes. \newline
\ioSample{} contains $12$ episodes per regime from \ioCore{} across $33$ documents. \ioFreeform{} spans $40$ corpus documents, $16$ in \ioPrefix{} and $24$ others in \ioLater{}. Its $60$ new episodes exclude \texttt{R3}. The requests omit slot IDs and synthetic labels. The displayed states include slot IDs. No revision matches the templates ($0/60$). \\
\textbf{Sources \& licenses} & \textsc{Zenodo10K} supplies $24$ \texttt{PPTX} decks ($17$ \texttt{CC-BY-4.0}, $4$ \texttt{CC0-1.0}, $2$ \texttt{MIT}, $1$ \texttt{CC-BY-2.0}). The $24$ \texttt{XLSX} workbooks come from \textsc{SpreadsheetBench} (\texttt{verified\_400}, \texttt{CC-BY-SA-4.0}). Files \texttt{manifest\_v6.json} and \texttt{UPSTREAM\_NOTICES.md} record source URLs, SPDX license links, creator credits, MIT notices, and SHA-256 digests. \newline
We release the code under \texttt{MIT} and synthetic \texttt{PPTX} episode metadata under \texttt{CC-BY-4.0}. The \texttt{XLSX} metadata includes cell and sheet excerpts and retains \texttt{CC-BY-SA-4.0} to meet ShareAlike terms. All $48$ files retain their original bytes and licenses, including upstream \texttt{core.xml} metadata in $44/48$ files and Excel \texttt{absPath} tags in $11/24$ workbooks. Under NTT's Evaluation License, we exclude \textsc{RevPropBench-120} files and provide only reproduction instructions and de-identified outcome flags. \\
\textbf{Quarantine \& integrity} & None of the $48$ files shares a name or SHA-256 digest with any of the $93$ development documents. Pairwise slide and sheet XML overlap is $0.0\%$. Filters protect DOIs, URLs, licenses, and slide numbers within a text run. Excluding $2/24$ decks with split text runs leaves $46$ documents. The main gains persist, but $4$ Holm-adjusted $p$-values rise above $0.05$ (Appendix~\ref{app:pos_kikuta}). \newline
Using pre-inference SHA-256 locks, \texttt{verify\_artifact.py} checks $49/49$ corpus hashes and symmetric $2\times 2$ and \texttt{Prev$_{\mathrm{perslot}}$} parity ($192/192$). It checks for proprietary files and local, project, or temporary paths in our code, JSON, and documentation. All $10/10$ tests in \texttt{test\_v6\_tier1\_adversarial.py} pass with the bundled \texttt{src/\_runtime/}. With \texttt{LibreOffice 24.2.7.2} Calc, $96/96$ cases ($41$ unique hashes) pass the locked checks, including $16/16$ gold and $52/52$ exact model deliveries. \newline
Offline reconstruction of $16{,}296$ trials finds $0$ mismatches in exact delivery or outcome. Checks cover $28$ \ioCore{} DP tests, the $46$-document Holm analysis, DP tests separating \texttt{Prev$_{\mathrm{perslot}}$} layout from $G_1$ plus instructions, cross-family $4$-arm results, coverage and safety at $50\%$ \texttt{opaque\_step}, de-cued \texttt{R3-Safe}, and both \textsc{RevPropBench-120} flags. The fixed-output replay ledger records $0/1{,}392$ changes to explicit edits and $0$ regressions. \newline
The scripts in \texttt{diagnostics/} check normalized field names, omissions and recoveries, document-level intervals, the examples in Tables~\ref{tab:matched_outputs}--\ref{tab:both_files}, and paired outcomes under masking. They verify the $24$ parsed \texttt{E2B} edits against the \texttt{R3-Unsafe} replay hashes. Its $10$ wrong deliveries span five pairs (Section~\ref{sec:res_ambiguity}). \\
\textbf{Uses \& limits} & We test revision interfaces, executor defaults, and post-parse gating under controlled conditions. These tests cannot certify deployment safety. Prompts show $8$--$13$ slots in English documents. We verify whole native files. The original oracle $G_1$ uses 4 operators and $0$ opaque steps, with $2$--$5$ nodes in \ioCore{} and $2$--$8$ across both suites. In \texttt{R2}, $16$ pairs hide rules and $8$ hide rows. \newline
A 6-pattern regex matches $126/192$ \ioCore{} requests. With equally likely branches, the accuracy ceiling is $156/192$ for \texttt{Preview} and $192/192$ for \texttt{Provenance}. All $24/24$ original \texttt{R3-Safe} requests share a phrase. The plan $\Pi_1$ covers all target slots in $52/60$ \ioFreeform{} episodes ($200/208$ slots overall). Within $\Pi_1$, revised positions form a prefix in $24/24$ \ioPrefix{} and $0/36$ \ioLater{} episodes. On \textsc{RevPropBench-120}, the $80$-edge cap truncates $27/120$ traces. \\
\textbf{Access \& maintenance} & Planned for separate public release as a self-contained archive with \texttt{verify\_artifact.py}, \texttt{per\_episode\_ledger.json}, \texttt{zero\_llm\_replay\_ledger.json}, \texttt{reconstruct\_from\_ledger.py}, \texttt{UPSTREAM\_NOTICES.md}, \texttt{DATASHEET.md}, versioned SHA-256 manifests, an optional upstream fetch script, and an errata log. \\
\bottomrule
\end{tabular}
\end{table}